\documentclass{article}

\makeatletter
\def\input@path{{iclr2027/}}
\makeatother
\usepackage{iclr2027_conference,times}

\usepackage{amsmath,amsfonts,bm}

\def\eqref#1{equation~\ref{#1}}

\def\1{\bm{1}}

\DeclareMathAlphabet{\mathsfit}{\encodingdefault}{\sfdefault}{m}{sl}
\SetMathAlphabet{\mathsfit}{bold}{\encodingdefault}{\sfdefault}{bx}{n}

\usepackage{hyperref}
\usepackage{url}
\usepackage{listings}
\usepackage{graphicx}
\usepackage{longtable}
\usepackage{array}

\newcolumntype{L}[1]{>{\raggedright\arraybackslash}p{#1}}
\makeatletter
\DeclareRobustCommand{\_}{\ifmmode\nfss@text{\textunderscore}\else\textunderscore\allowbreak\fi}
\makeatother

\hypersetup{
  colorlinks=true,
  urlcolor=blue
}

\AtBeginDocument{%
  \addtocontents{toc}{\protect\value{tocdepth}=-1\relax}%
}

\title{Mathematica Incognita: Characterizing\\ Open-Ended Mathematical Exploration in\\ Language Models}
\author{
    Sabrina Reguyal
  \thanks{%
    \raggedright
    Correspondence to \texttt{sreguyal@stanford.edu}.\\
    Code \& data available at:
    \href{https://github.com/sreguyal/mathematica-incognita}
         {\texttt{github.com/sreguyal/mathematica-incognita}}.%
} \\
    Stanford University\\
    \And
    Noah D. Goodman \\
    Stanford University
}

\iclrfinalcopy

\begin{document}

\maketitle
\lhead{} 
\begin{abstract}
Mathematics has long depended on problem-solving as a guidepost for structuring and measuring progress---a methodology that is strongly reflected in the development of mathematical AIs. However, open-ended exploration, as well as the related activities of theory building and asking new research questions, remain under-studied capabilities of language models. In order to evaluate open-ended exploration of language models, we develop a suite of problem-solving tasks within equational theories---sets of equational axioms that define an algebraic structure. This area of math is particularly useful for model evaluation due to the ease of instantiating diverse, self-contained theories that are rarely described in literature, as well as the possibility of using automated reasoning tools to generate problems within these theories which remain difficult for frontier language models. 
Our experimental tasks evaluate two desiderata of successful explorations: future utility and idea diversity. 
As a proxy for future utility, we measure the improvement in problem-solving performance when models are provided with an exploration document. We observe clear but uneven benefits from exploration across models and theories, some of which reveal differences in model behavior during the open-ended exploration task.
To measure idea diversity, we implement an automated reasoning query tool which enables unambiguous comparison of research ideas across different explorations. We observe a shared core and long tail of useful ideas across models.
As language models advance in solving research math problems, studying their behavior during open-ended exploration will become increasingly important for comprehensive understanding of their research capabilities.

\end{abstract}

\section{Introduction}
\label{sec:introduction}

The ambition to automate mathematical reasoning has long been intertwined with the broader goal of describing all aspects of learning and intelligence in terms precise enough to computationally simulate
\citep{turing1950computing,mccarthy1955dartmouth}.
Although LLM-based agentic research systems have recently made dramatic strides in mathematical problem-solving, with notable breakthroughs in long-standing open questions \citep{alon2026remarks,alpoge2026euler,openai2026navierstokes},
these advances do not give a comprehensive account of model capabilities across the range of mathematical intellectual activity.
In particular, model capabilities in open-ended exploration and theory-building remain understudied and poorly understood.

A notable challenge in evaluating open-ended mathematical exploration capabilities is the lack of a standardized, quantifiable metric. In order to ground our study, we focus on two desiderata of an exploration's outputs: utility in solving unencountered problems and idea diversity. These exploration outputs may take the form of new constructions or conceptual frameworks, as in theory-building, or of new questions and solutions within an existing theory \citep{gowers2000two,mishra2025matter}. We identify these desiderata because exploration outputs with future utility or a novel perspective 
help other mathematicians advance their own explorations. In this way, exploration drives progress in the field, which in turn supports further exploration in a self-reinforcing cycle.



\begin{figure}[!ht]
    \centering
    \includegraphics[width=\textwidth]{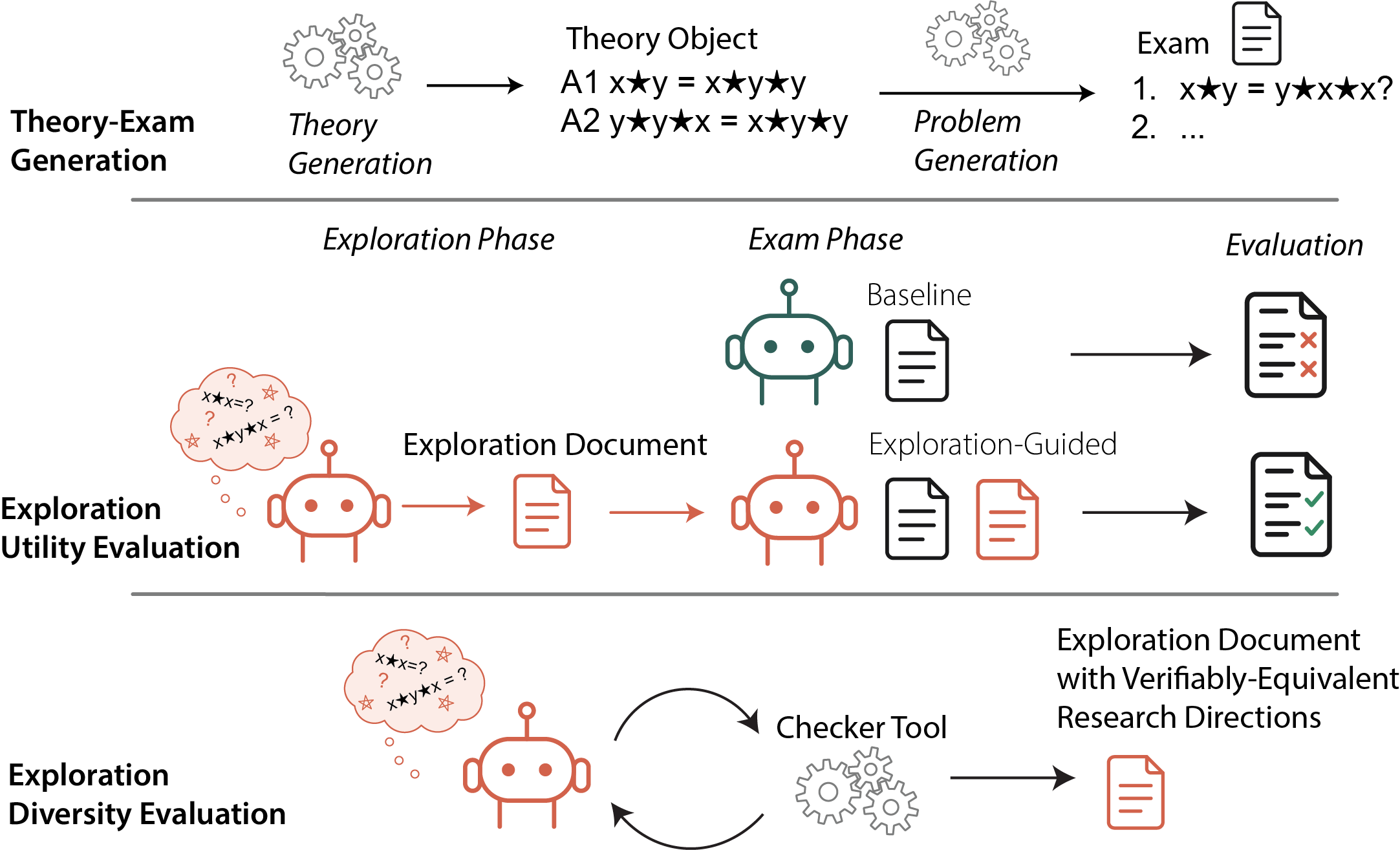}
    \caption{Overview of open-ended mathematical exploration evaluation. During theory-exam generation, we instantiate equational theories---equations that define an algebraic structure---together with difficult exams about each theory object using purely automated reasoning methods. In our first experimental task, we evaluate \textit{exploration utility} achieved by language models based on the usefulness of open-ended theory exploration documents. This usefulness is judged based on the exam performance improvement of an exploration-guided model relative to a naive baseline model. In our second experimental task, we evaluate \textit{exploration idea diversity} of language models. We implement a checker tool that offers models the ability to verify interesting equations and countermodels. The limited format of the checker tool interface allows for unambiguous comparison of research directions across model exploration sessions.}
    \label{fig:fig1}
\end{figure}

Based on this perspective of successful mathematical explorations,
we introduce a framework for evaluating open-ended exploration by language models that measures our desiderata of future utility and idea diversity through experimental tasks. We ground our framework within the space of equational theories---sets of equations that define an algebraic structure---because this setting makes it easy to automatically generate exotic equational theory objects and difficult problems within many of them. 

First, we instantiate pairs of equational theories and exams using various computational and automated reasoning tools, such as automated theorem provers and SMT solvers. Next, we prompt language models to explore the individual theories and develop their own research directions. 
The utility of the resulting exploration documents is measured by the improvement in a language model’s exam performance when given the document, compared with a baseline in which it is not provided.
A more detailed illustration of this procedure is provided in Figure \ref{fig:exam_evaluation_explainer}.
Furthermore, we assess idea diversity by measuring overlap in models' research plans across repeated exploration runs, during which models are given access to rudimentary automated reasoning tools. 


Although previous studies have formulated the task of automated mathematical exploration, each of these defined a setting in which programs build theories from scratch. One body of work defined programs that apply production rules to derive new concepts according to interestingness heuristics, either defined a priori or learned \citep{lenat1976artificial,colton2012automated,tsoukalas2025learning}. Another body of work posed theory-building as a game with intrinsic rewards, which was implemented via a conjecturing-proving loop that solved increasingly difficult conjectures \citep{poesia2024learning}. 
These studies aimed to show that systems could discover rich, previously unseen mathematical structure. The systems therefore were launched \textit{tabula rasa}, with access only to the most basic concepts.
As such, our study provides novel insights on the open-ended exploration of highly-capable language models that have already learnt the breadth of human mathematics.


Towards the goal of evaluating mathematical explorations of language models, we make the following contributions:

\begin{itemize}

\item We define a framework for studying mathematical open-ended exploration and theory-building capabilities in language models based on automated generation of equational theories and accompanying exams.
\item We apply this framework to a two-phase explore--exam task that evaluates frontier models for their capabilities in generating useful open-ended explorations. 
\item We observe notable yet uneven benefits on model exam performance from prior exploration, demonstrating that language models have not solved evaluation of future utility during open-ended exploration.
\item We implement an alternative exploration setting with a checker tool that enables unambiguous comparison of idea diversity during open-ended discovery and report preliminary results showing a shared core and long tail of useful ideas on repeated exploration runs.

\end{itemize}

\section{Related Work}
\label{sec:related-work}

\paragraph{Problem-solving Math-AI systems.}
The field of AI for math has focused greatly on developing AI systems that can solve increasingly difficult math problems. Notable benchmarks include AIME and IMO problems formalized in miniF2F~\citep{zheng2022minif2f}, undergraduate competition problems in PutnamBench~\citep{tsoukalas2024putnambench}, and math research lemmas in First Proof~\citep{abouzaid2026first}. \citet{georgiev2025mathematical} described the use of the AlphaEvolve coding agent to explore the construction of solutions to a set of problems in fields ranging from combinatorics to number theory. AI systems have recently been used to resolve longstanding research problems such as the Erd\H{o}s unit distance conjecture~\citep{alon2026remarks} and progress towards a candidate solution for Navier-Stokes~\citep{openai2026navierstokes,alpoge2026euler}. 

\paragraph{Automated theory-building.}
Lenat's AM used predefined heuristics to guide the construction and investigation of elementary mathematical concepts ~\citep{lenat1976artificial}. Colton's HR system combined production rules for concept formation with conjecture generation from examples, interestingness measures, and automated tools for proving or refuting conjectures~\citep{colton2012automated}. More recent work in this space has leveraged transformer-based models to learn criteria for directing search. Minimo posed theory building as a game with intrinsic rewards, which was implemented via a conjecturer-prover system that jointly learned to conjecture and prove theorems from axioms~\citep{poesia2024learning}. FERMAT implemented a symbolic environment in which an LLM-based evolutionary algorithm synthesized interestingness measures that guide the application of production rules~\citep{tsoukalas2025learning}. A separate line of recent research aimed to develop mathematical exploration using formal methods ~\citep{johansson2021conjectures}.



\paragraph{Equational Theories Project.}

The Equational Theories Project (ETP), which ran from September 2024 to April 2025, had the goal of determining the implication graph of single equational theories of order at most 4 \citep{bolan2025equational}. 
The motivation of this project was to demonstrate a framework for large-scale collaboration across both professional and amateur mathematicians with machine assistance. 
Over the course of the project, most machine-assisted results were derived from automated theorem provers rather than LLMs. 
Following this competition, the Foundation for Science and AI Research published an AI benchmark for solving these equational implications \citep{sair_equational_theories_benchmark}. In contrast, our work instantiates 2-axiom equational theories; develops a wider suite of problems around these theories; and uses the exams as a means to probe open-ended exploration, rather than as a raw evaluation of problem-solving ability.
\section{Equational Theories as a Microcosm of Math}
\label{sec:equational}

Here we introduce equational theories, describe automated methods for instantiating them and writing problems about them, and explain how several of their properties make them a useful model for studying general mathematical activity.

\subsection{Preliminaries}
\label{sec:equational_preliminaries}

Equational theories are a syntactic description of certain algebraic structures. Algebraic structures, in turn, are fundamental objects of study in mathematics which consist of an interpreted set $S$ and a collection of interpreted operations on $S$. Additional background is supplied in Appendix \ref{app:eqtheory}.

An equational theory is specified by three components: a set, a collection of operations, and equational axioms which specify the behavior of the operations over the set. Notably, equational theories are limited to equational axioms and universally quantified variables.

We now introduce several useful definitions. 
The \textit{signature} of an equational theory specifies the available operation symbols together with their arities, or their specified number of inputs. 

Any algebraic structure over the theory's signature that satisfies all of the axioms is a \textit{model} of the theory; for example, groups could be a model for a given equational theory. Finite models can be described using model tables, which specify the output of each operation for every possible combination of elements in the set.

Axioms can be used to derive new equations---equational consequences---by applying axioms. Equational consequences hold in every model satisfying the axioms, which is called being \textit{entailed} by the theory. Alternatively, one can say an equational consequence \textit{follows} from the theory. 

Finally, it is useful to note that entailment and non-entailment admit different forms of evidence. Entailment is proven through sequences of equations created by applying the axioms. On the other hand, non-entailment is proven through a \textit{countermodel}: a counterexample model of the axioms $A$ with an assignment under which either side of the equational statement differs.

\subsection{Instantiating theory objects}
\label{sec:equational_theory_gen}

Equational theories represent a huge space of theory objects that can be programatically generated, thereby offering a highly convenient testbed for evaluating language model performance on understanding and exploring arbitrary mathematical theories.

\paragraph{Generating axioms.}
A signature specifies the operation symbols and their arities, which are then applied to write well-formed expressions. This information can be translated directly into production rules of a grammar for equational axioms, as shown in Listing~\ref{lst:axiom_generation}. From this grammar, one 
can then generate arbitrary equations recursively by repeatedly applying the production rules.

\begin{lstlisting}[float=t,captionpos=b,caption={Grammar for candidate axioms over one binary operation and additional conditions.},label={lst:axiom_generation},basicstyle=\ttfamily\normalsize,columns=fullflexible,keepspaces=true,frame=single,mathescape=true]
variable ::= x | y | z
term     ::= variable | (term $\star$ term)
axiom    ::= term = term

For an axiom s = t, require:
  nodes(s), nodes(t) <= 5
  depth(s), depth(t) <= 2       (variables have depth 0)
  Vars(s) = Vars(t)
  2 <= |Vars(s)| <= 3
  s and t are syntactically distinct

\end{lstlisting}

We confined our study to a subset of equational theories on a simple signature in order to scope the computational demands of theory selection and exam generation. In particular, we generated axioms over a signature consisting of a single binary operation and defined the grammar over a set of three variables $\{x, y, z\}$. We further restricted ourselves to short, regular axioms in which each side has at most five syntax-tree nodes and depth at most two, with the same variable
set on both sides. Finally, we instantiate two-axiom equational theories by selecting pairs of identities.  Equation \ref{eq:axiom_shapes} demonstrates examples of the resulting axioms.

Example axiom shapes considered in our study:
\begin{equation}
\label{eq:axiom_shapes}
\begin{aligned}
x\star y &= y\star x\\
x\star y &= x\star(x\star y)\\
(x\star y)\star z &= (x\star z)\star y\\
\end{aligned}
\end{equation}

\paragraph{Selecting equational theories.} Although specifying the grammar allows us to write arbitrary
theories, this set contains various redundancies and degeneracies, such as a theory being another's mirror, or a second axiom being entailed by the first. Furthermore, we want to instantiate theories that are more unfamiliar to support the difficulty of our task, so we filter for associativity which is prevalent in well-known algebraic structures such as groups and groupoids. Finally, we want theories that contain enough structure to derive many new consequences, so we filter for a minimum number of consequences and a minimum number of rewrite steps that continues to derive new ones. We describe these considerations in Table~\ref{tab:theory_filters}.

Although we made various design choices in selecting our equational theories in this way, the grammar-based generation and the following open-ended exploration evaluations we describe could in principle be extended to arbitrary equational theories. As such, we believe these methods could be broadly useful to experiment with more challenging setups of our exploration tasks as well as to develop alternative evaluations.  


\subsection{Generating theory exams}
\label{sec:equational_problem_gen}

Equational theories have further appeal as a testbed for language model evaluation due to the ease of using automated techniques for continuously generating new problem statements that are difficult for frontier models and not present in previous instantiations of the task. We introduce a procedure to generate several problem types that probe different types intuitions within an equational theory.

\paragraph{Problem generation}

Our problem format asks whether an identity is entailed by the axioms or additional premises without requesting a proof or countermodel. The response expected from a language model consists of a single JSON object: \texttt{\char`\{"answer":"follows"\char`\}} or
\texttt{\char`\{"answer":"does\_not\_follow"\char`\}}. The proving machinery we use for writing and certifying correctness of problems consists of symbolic rewriting implemented in Python, the automated theorem prover Vampire for proving entailments, and the SMT solver cvc5 for searching for satisfying interpretations/countermodels \citep{kovacs2013vampire,barbosa2022cvc5}.

Based on our question format, we have two main paradigms of deriving questions: a bounded, breadth-first rewriting search to derive entailed consequences, as well as identity proposal paired with a combined solver that determines if the proposal is entailed or refuted. The combined solver consists of bounded rewriting search, followed by a Vampire entailment check, followed by cvc5 countermodel search depending on if the previous check fails to resolve an answer. All of these checks may fail, in which case the problem candidate is rejected as unresolved. Accepted questions come with an answer of entailment or refutation that is certified by rewrite steps, Vampire entailment, or a countermodel.

In order to cover a range of possible mathematical intuitions, we write problems of a variety of formats described in 
Table~\ref{tab:equational_problem_types}. Further implementation details of each of these problem types are described in Appendix \ref{app:question_construction}.

\begin{table}[t]
\caption{\textbf{Problem types.} In order to probe a range of mathematical intuitions within a theory, we generate several formats of problems.}
\label{tab:equational_problem_types}
\begin{center}
\setlength{\tabcolsep}{4pt}
\renewcommand{\arraystretch}{1.15}
\begin{tabular}{@{}L{0.17\linewidth}L{0.47\linewidth}L{0.30\linewidth}@{}}
\hline
Problem type & Typical question & Theory intuition \\
\hline
Basic properties & Does $(x\star y)\star z=x\star(y\star z)$ hold? & Familiar algebraic laws \\
Equational consequences & Does $(x\star(x\star z))\star x=(z\star z)\star((z\star z)\star x)$ hold? & Knowledge of theorems entailed by axioms  \\
Additional assumptions & Additionally assume $(x\star y)\star z=x\star(y\star z)$ universally. Does $x\star y=y\star x$ hold? & Consequences under stronger premises \\
Axiom ablation & Omit $A_2$ and assume only $A_1$. Does $(x\star y)\star z=x\star(y\star z)$ hold? & Which conclusions depend on which axioms \\
Derived structure & Define $u(x)=x\star x$ and $p(x,y)=x\star(x\star y)$. Does $u(p(x,y))=p(u(x),u(y))$ hold? & Behavior of derived operations \\
\hline
\end{tabular}
\end{center}
\end{table}

A final consideration at this step is whether or not the problems meet a certain level of difficulty such that the evaluation does not quickly saturate. As such, we filter out problems for which entailment can be proved in less than two rewrite steps or refuted with a countermodel of size 2.
\paragraph{Exam selection.}
Once we have generated problems for a given theory, we assemble them into an exam, requiring a minimum number of problems per problem format. Furthermore, the exam as a whole, as well as each of the problem types, required a balance of half entailed/half refuted answers to prevent an above chance strategy that didn't require math knowledge, or to bias a solver strategy towards proof vs. countermodel solving strategies. One exception was the basic properties question, which accepted an entailed/refuted imbalance offset by additional equational question(s) as the balance of basic properties cannot be enforced on a theory.

Under these procedures, we set a minimum number of problems to generate and do not continue evaluating a theory for which these methods do not create an acceptable exam. Furthermore, we implement an additional difficulty screening step based on performance of GPT-5.6 Sol (medium) on the exam given a budget of 2,000 tokens per problem. If the performance is above 60\%, we do not retain the exam and its associated theory in our task, again with the aim of maintaining difficulty of the evaluation. 

The full equational theory filtering and selection process is described in Appendix \ref{app:theoryfiltration}. We provide experimental results on two theory-exam pairs that are filtered out by exam difficulty in Appendix \ref{app:above60_completion}, demonstrating that the difficulty filter does not introduce dramatic unwanted confounds. All equational theories explored in this study are listed in Appendix \ref{app:theory_catalogue},  and an example of an automatically-generated exam is given in Appendix \ref{app:pair1199_exam}.

\section{Experiments}
\label{sec:experiments}

Based on the selected equational theories and their generated exams, we go on to develop a set of experiments that probe the theory exploration capabilities of frontier models. Within this study, we consider GPT-5.6-sol, Claude-Sonnet-5, and GLM-5.3, all queried on medium effort through Open Router.

\subsection{Future utility of exploration}
\label{sec:experiments_1}

Our first experimental task evaluates an LLM's ability to generate an exploration of an equational theory that will be useful for solving future unspecified problems. As a proxy for this future utility, we measure the performance improvement on an unseen exam of a model instance provided with an exploration document relative to a naive baseline.

\paragraph{Exploration phase.} 
We prompt language models to explore 30 equational theories without supplying specific research directions or problems to guide the model outputs. Importantly, we do not indicate that the outputs will be used for any downstream task. The text of the prompt is provided in 
Listing~\ref{lst:equational_exploration_prompt}. We then summarize the resulting explorations to a target of 500 tokens using a query to the same model family in order to roughly equalize exploration lengths across model families and runs.

\paragraph{Exam phase.} We run two conditions of model instances for comparison: a naive baseline which sees the theory for the first time together with an exam question, and an explorer-guided condition which is provided with a document from the exploration phase. In order to prevent theory knowledge gained during a problem solution from affecting the rest of the exam, each question is submitted to the model under evaluation in a separate query.

We evaluate performance based on the number of questions a model instance is able to correctly answer at a given per-question token generation threshold, up to a maximum of 10,000 tokens. Each model family is evaluated over 3 baseline and 3  exploration-guided runs. We also evaluate cross-model transfer by evaluating each test-taking model with exploration documents from each of the three model families, thereby separating the exploration education from the exploring model's own exam-taking behaviors.

For normally completed responses, the grader reads an opening JSON field named \texttt{answer} with value \texttt{follows} or \texttt{does\_not\_follow}. 
Scoring uses the first parsed label and ignores subsequent text.

\begin{figure}[!ht]
    \centering
    \includegraphics[width=\textwidth]{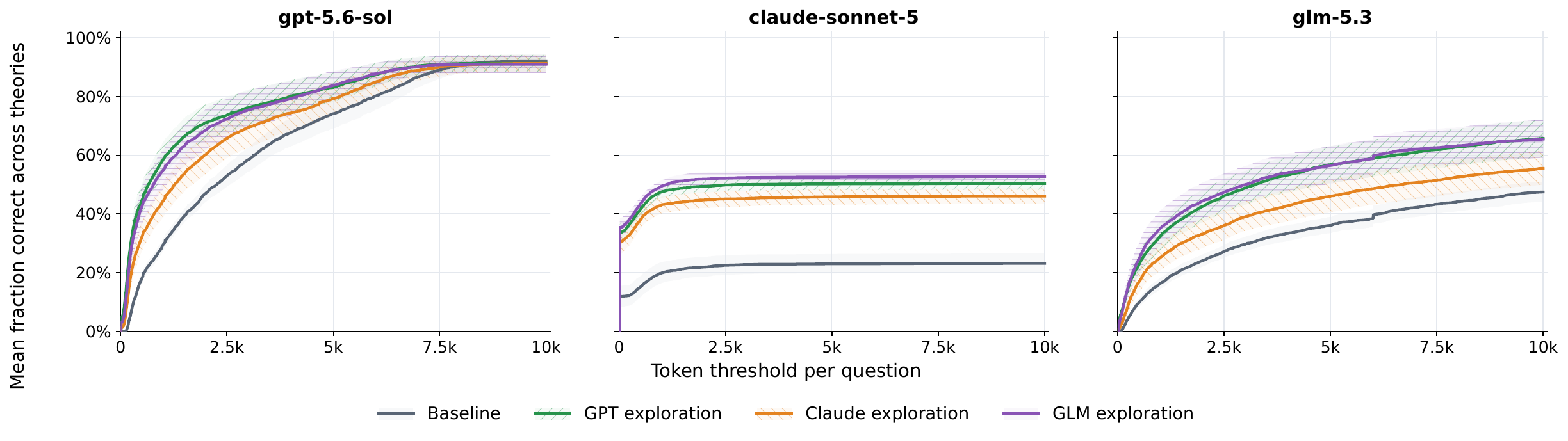}
    \caption{Accumulation curves of correctly-answered questions, averaged equally over 30 theories with 3 runs each of baseline exam and exploration-guided exam. Exam performance of the model indicated in subplot titles is shown for different exploration conditions. Shaded bands show  95\% CI's derived from hierarchical bootstrap confidence intervals (10,000 resamples).}
    \label{fig:fig2a}
\end{figure}

\paragraph{Language models generate useful explorations.}
All of our evaluated models demonstrated improvements in exam performance when provided with an exploration document compared with the baseline, as depicted in Figure \ref{fig:fig2a}. These results demonstrate that, within our exploration setting, language models are able to discover useful mathematical concepts even without a concrete task. Although our interest lies in model behavior when prompted to do open-ended study, we provide comparison exam performance with similar token-budget preparations that are more explicit about the later exam task in Appendix \ref{app:preparation_comparison}. Interestingly, we find that open-ended exploration confers performance benefits that are comparable or even a little better than alternate, explicit exam preparations.

In the case of GPT-5.6, the explorer-guided model is able to solve more problems with a much lower token threshold, whereas at higher token thresholds, the baseline model is able to achieve parity. At 10,000 tokens, GPT-5.6 Sol reaches 92.1\% accuracy at baseline and 91.2\% with same-model exploration. On the other hand, Claude Sonnet-5 and GLM-5.3 both exhibit constant performance gains across all token thresholds. Notably, GPT- and GLM-based exploration documents consistently confer comparable exam performance improvements across exam-taking models, with Claude exploration documents consistently helping less. 

\begin{figure}[!ht]
    \centering
    \includegraphics[width=\textwidth]{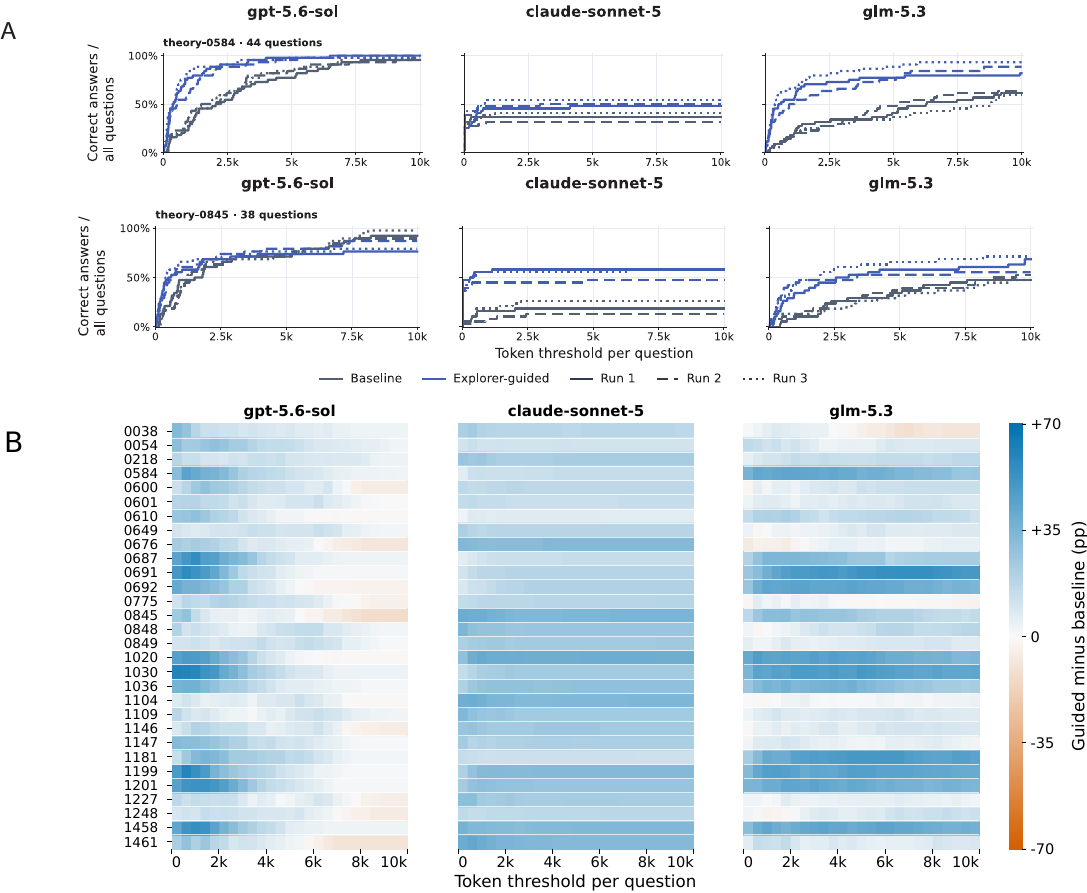}
    \caption{(A) Per-run exam completion curves for baseline and same-model exploration conditions on two example theories. (B) Difference in cumulative accuracy between same-model exploration and baseline per theory, averaged over three runs per condition.}
    \label{fig:fig2b}
\end{figure}

\paragraph{Exploration utility varies across models, theories, and problem types.}
Although we find that exploration is beneficial for problem solving on hidden surprise exams, the utility of these explorations varies across models, theories, and problem types. When plotting accumulation curves on individual theories, we find that on some theories, explorations are helpful, whereas on others, exploration can actually hurt exam performance, as shown in Figure \ref{fig:fig2b}A. The theories over which these explorations help or hurt differ across models, as shown in Figure \ref{fig:fig2b}B.

Table~\ref{tab:utility_answer_types} compares performance on entailment and non-entailment questions at the 2,000-token threshold. We observe differences in exam-taking performance on these two types of questions, which require different problem-solving strategies (proof and countermodel, respectively). Exploration improves accuracy more on non-entailment than entailment questions across all models. For Claude Sonnet 5, the proportion of all questions receiving a quick refutation answer at this budget rises dramatically from 21\% to 42\%. At the same threshold, basic properties, equational consequences, and derived structure are the three question types with the largest accuracy gains for each model (Table~\ref{tab:acc_question_types}).

\begin{table}[!ht]
\caption{Accuracy and response proportions at a 2,000-token threshold on the 30 theories in Figure~\ref{fig:fig2a}. Explore uses a same-model exploration. Accuracy divides correct answers by all questions of a given label of entailed or non-entailed. Response proportions divide predictions of that label by all questions. Values average three runs within each theory, then weight theories equally. Invalid, truncated, and later responses are counted in the denominators.}
\label{tab:utility_answer_types}
\begin{center}
\setlength{\tabcolsep}{3pt}
\begin{tabular}{@{}l@{\hspace{10pt}}cc@{\hspace{18pt}}cc@{\hspace{18pt}}cc@{}}
\hline
\noalign{\vskip 5pt}
 & \multicolumn{2}{c@{\hspace{18pt}}}{\shortstack[c]{GPT-5.6 Sol\\(\%)}} & \multicolumn{2}{c@{\hspace{18pt}}}{\shortstack[c]{Claude Sonnet 5\\(\%)}} & \multicolumn{2}{c@{}}{\shortstack[c]{GLM-5.3\\(\%)}} \\[4pt]
Answer & \makebox[32pt][c]{Base} & \makebox[32pt][c]{Explore} & \makebox[32pt][c]{Base} & \makebox[32pt][c]{Explore} & \makebox[32pt][c]{Base} & \makebox[32pt][c]{Explore} \\
\hline
\noalign{\vskip 4pt}
\multicolumn{7}{@{}l}{\textbf{Accuracy}} \\[2pt]
Entailed & 55.4 & 70.0 & 17.6 & 36.9 & 35.9 & 58.3 \\
Non-entailed & 38.6 & 72.1 & 26.2 & 52.5 & 12.3 & 30.6 \\
\noalign{\vskip 4pt}
\hline
\noalign{\vskip 4pt}
\multicolumn{7}{@{}l}{\textbf{Response proportions}} \\[2pt]
Entailed & 27.7 & 35.1 & 9.3 & 22.7 & 20.5 & 32.4 \\
Non-entailed & 19.6 & 36.5 & 20.6 & 41.9 & 8.4 & 17.1 \\
\noalign{\vskip 4pt}
\hline
\end{tabular}
\end{center}
\end{table}



\subsection{Idea diversity of exploration}
\label{sec:experiments_2}

Our second experimental task evaluates an LLM's ability to generate diverse ideas during open-ended exploration across 15 equational theories. To formulate this quality in an easily-verifiable manner, we introduce a limited querying interface to automated reasoning capabilities for models to use during their exploration sessions. We then evaluate the diversity of the model queries to this checker tool over repeated runs.

\begin{figure}[!ht]
    \centering
    \includegraphics[width=\textwidth]{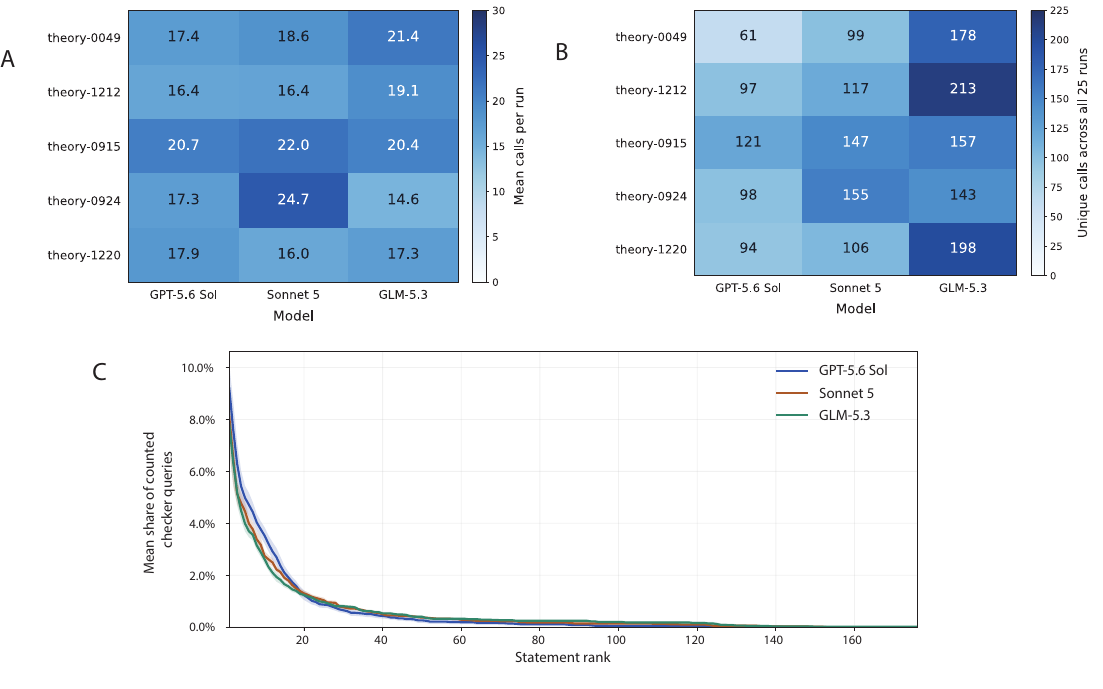}
    \caption{(A) Average number of checker calls per model on 5 example theories across 25 runs. (B) Total distinct queries sent to the checker across runs on 5 theories. (C) Average rank-frequency plot of checker calls averaged across 15 theories. 95\% CI calculated using a bootstrap over theories.}
    \label{fig:fig3}
\end{figure}

\paragraph{Checker-assisted exploration.}
We implement a limited checker tool so that model explorations specify well-defined mathematical objects for their study, which can then be used to unambiguously compare the ideas explored within a natural language transcript.

The checker tool interface requires the language model to specify the exact mathematical artifact for test. There are two types of queries it can make: \texttt{check\_entailment}, which submits one
equation to cvc5 bounded proof and finite-model search, and \texttt{check\_countermodel}, which submits a model table and a statement to a model checker. Each of these allow for up to three optional additional assumptions. The first query returns
\texttt{proved}, \texttt{refuted\_entailment}, or
\texttt{unresolved}, whereas the latter returns \texttt{refuted\_countermodel} if the countermodel is successful and \texttt{invalid\_countermodel} otherwise. 
In this setting, the exploration prompt in Listing~\ref{lst:equational_exploration_prompt} is extended with basic formatting instructions for use of the checker tool. Any queries to the checker tool that do not conform to the specified format return unresolved.

\paragraph{Evaluating idea diversity across repeated exploration runs.}
In order to evaluate the diversity of ideas that a language model studies during open-ended exploration, we sample 20 checker-assisted exploration sessions per model per theory. These exploration sessions have a budget of up to 30k tokens and up to 30 checker queries. Most explorations did not use the full query budget, as seen in Figure \ref{fig:fig3}A. We then study the recurrence of checker queries across same-theory model runs.

\paragraph{Language model exploration queries have a shared core and a useful long tail.} 
Although on average, different models query the checker a similar number of times, they exhibit  differences in query diversity as measured by number of unique queries (Figure \ref{fig:fig3}B),
with GLM-5.3 generating the most diverse set of queries. 
This trend is also reflected in the longer tail of queries seen in Figure \ref{fig:fig3}C. For each model and theory, we rank statements by query frequency, then average the share of valid checker calls at each rank across 15 theories. 

In order to evaluate if there was useful content in rare checker queries, we developed a preliminary LLM-Judge framework described in Appendix \ref{app:query_usefulness} which labeled each query for its usefulness based on content and exploration context. We found that across models, about a quarter to a half of queries made only once across runs were useful, supporting the interpretation that the long tail of queries does contain useful information.

\section{Discussion}
\label{sec:discussion}

We introduced a framework for studying open-ended mathematical exploration in frontier language models which uses the domain of equational theories as a testbed for instantiating a large number of exotic theories, many of which have significant explorable structure. This framework evaluates the ability of a model to generate information that is useful for solving future, unknown problems, as well as its ability to generate diverse research directions. We evaluated the ability of three of these frontier models using this framework and found that although models demonstrate a benefit on unseen problems after open-ended mathematical exploration, these benefits are unevenly distributed across theories, models, and question types. Furthermore, idea diversity as represented by automated reasoning tool queries differs across models. As such, open-ended exploration is a capability in language models that can be improved.

A notable future direction for this work is to do further qualitative analysis on the exploration and problem-solving transcripts. We used GLM-5.3, for which all of the reasoning tokens are unencrypted, which we believe will contain interesting exploration behavior to characterize. Although the GPT and Claude transcripts do not contain the full chain of thought, they should similarly contain some interesting characterizable behaviors. For example, the visibly lower performance of Claude exploration documents across all exam-takers likely reflects a combination of suboptimal priority management during exploration as well as a difference in idea communication approach.
\subsection*{AI use statement}

In this work, we used generative AI tools for implementing methods, helping develop theoretical models or conceptual frameworks, proposing or refining hypotheses, designing or providing feedback on research methodology or experiments, supporting qualitative and thematic data analysis, and interpreting results.

We have not used generative AI tools for generating synthetic data sets,
and formulating mathematical claims, providing critical ingredients for proving mathematical claims, assisting in the writing of proofs, assisting with translation, and cleaning and reformatting dataset are not applicable to this work.

Additionally, we used generative AI tools for modifying scientific figures and suggesting experimental parameters. We have reviewed all AI-assisted work. LLM-generated code was verified and tested for correctness
by authors. We take responsibility for the final content of this work,
including text, claims or artifacts produced with the aid of generative AI.

\subsection*{Acknowledgements}

SR was supported by the Stanford Electrical Engineering First-Year PhD Departmental Fellowship and NSF GRFP. This work was also supported by a DARPA award under agreement HR0011262E020.

We would like to thank Rahul Saha and Ben Prystawski for their support throughout the project. We would also like to thank Anton Xue, Michael Y. Li, Gabriel Poesia, and Marcel R\o d for useful discussions and/or feedback on the final manuscript.

\bibliography{references}
\bibliographystyle{iclr2027/iclr2027_conference}

\clearpage
\appendix
\setcounter{figure}{0}
\renewcommand{\thefigure}{S\arabic{figure}}
\renewcommand{\theHfigure}{S.\arabic{figure}}
\addtocontents{toc}{\protect\value{tocdepth}=2\relax}
\section{Appendix}
\label{sec:appendix}

\begingroup
\renewcommand{\contentsname}{Appendix contents}
\tableofcontents
\endgroup

\clearpage
\subsection{Overview of the exam-based evaluation}
\label{app:exam_evaluation_overview}

\begin{figure}[!ht]
\centering
\includegraphics[width=\textwidth,height=0.85\textheight,keepaspectratio]{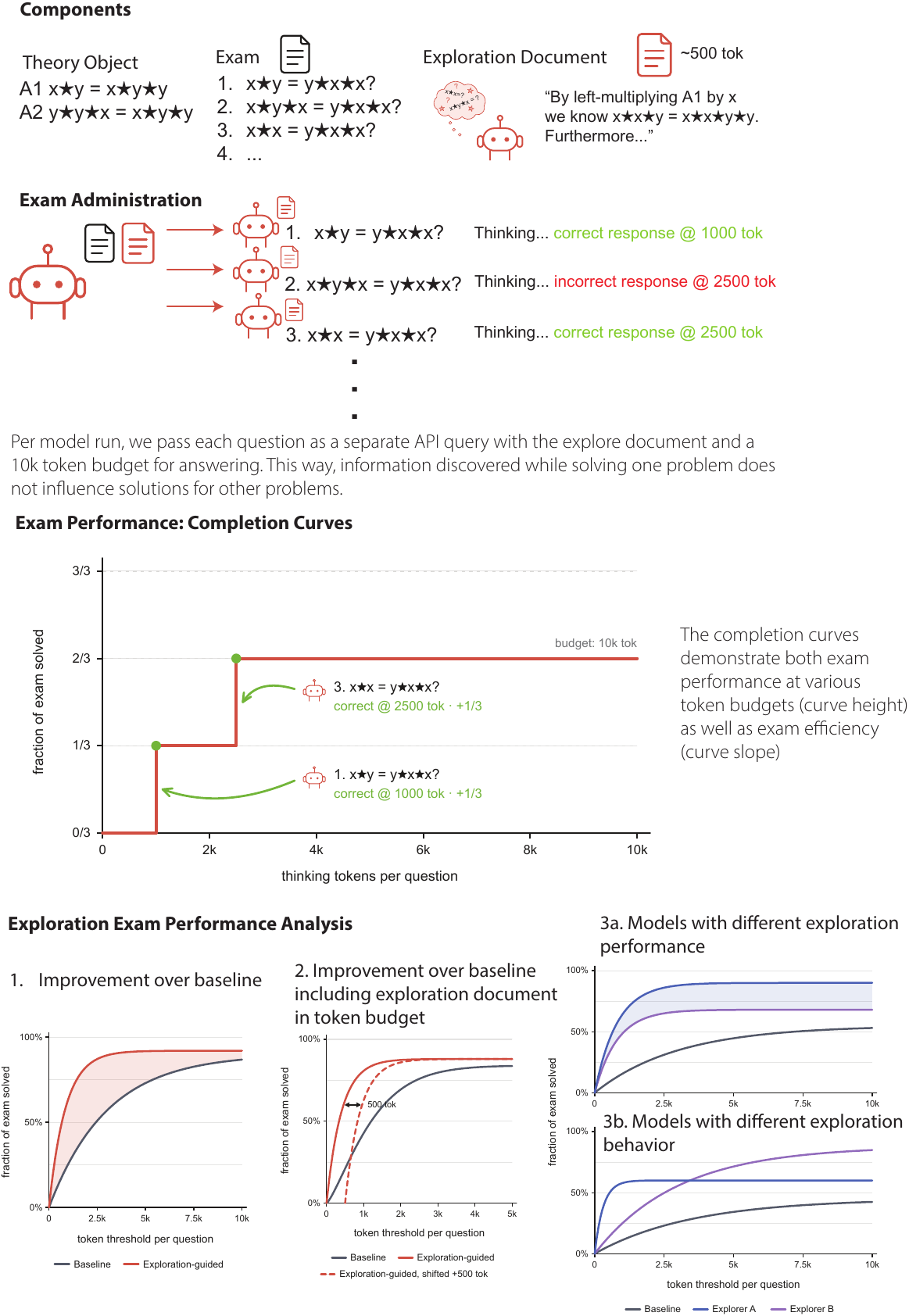}
\caption{Detailed illustrated overview of the exam-based evaluation.}
\label{fig:exam_evaluation_explainer}
\end{figure}
\clearpage
\subsection{Equational theory supplement}
\label{app:eqtheory}

Groups are a notable example of an algebraic structure: they are highly useful for representing symmetries and geometric transformations, and as such have been applied to a broad range of mathematical and scientific problems, from demonstrating the impossibility of a general solution to a quintic polynomial to classifying molecular and crystalline structures. 

As a motivating example, the class of groups can be described as an equational theory by specifying the domain, operations, and axioms as follows. Over the set $G$ and the operations $\{\cdot, {}^{-1}, e\}$, 
we specify the axioms:

\begin{enumerate}
    \item Associativity. $(x \cdot y ) \cdot z = x \cdot (y \cdot z)$
    \item Identity. $e \cdot x = x$
    \item Inverse. $x^{-1} \cdot x = e$
\end{enumerate}

Under this definition, an algebraic structure is called a group when each axiom holds under every assignment of its variables to an element in $G$. 

\subsection{Equational theory generation}

\paragraph{Breadth of equational theory space. } Although we scope out a highly-specific region of the space of equational theories for our project, the space of equational theories is enormous. Relaxing any of our restrictions to signature, variable count, number of axioms, and term size dramatically increases the number of theories. For example, by expanding the term specifications to allow for max seven nodes and depth of three, the number of identities grows to 4,868, and the number of two-axiom theories grows to $\binom{4868}{2}=11{,}846{,}278$.

Given the breadth of the number of theories, it is difficult to explore the space of all of these theories. This is reflected in the literature, as the past decades have documented several notable cases of discoveries of surprising structure in equational axiomatizations that were not obvious before -- single axiomatizations, equational theories project. The range of this space of theories, when considered together with the ease of defining a grammar for generating arbitrary theorems, makes equational theories highly interesting for developing challenges for language models.

\clearpage
\subsection{Problem types and construction methods}
\label{app:question_construction}

The procedure for rewrite-based consequence generation/search is described in Listing \ref{lst:rewrite_mining}:

\begin{lstlisting}[captionpos=b,caption={Pseudocode for deriving consequences from the axioms through breadth-first rewriting. Search stops when a budget of visited (starting expression, term) pairs is exhausted.},label={lst:rewrite_mining},basicstyle=\ttfamily\normalsize,columns=fullflexible,keepspaces=true,frame=single]
Input: axioms, starting expressions, maximum rewrite depth

For each starting expression s:
    current expressions = {s}
    # Example: s = x * (y * z)
    # Example axiom: x * y = y * x

    Repeat up to the maximum rewrite depth:
        Find new expressions t obtainable from the current
        expressions by applying one axiom, in either direction,
        anywhere inside.
        # Apply commutativity to s.
        # First round includes (y * z) * x:
        #
        # Apply commutativity to the inner expression y * z.
        # Second round includes (z * y) * x:

        Discard expressions that are too large or already visited.

        Record s = t for each new expression t, saving its
        rewrite path.
        # We have x * (y * z) = (z * y) * x.

        Use the new expressions as the next round's current
        expressions.
\end{lstlisting}

The current question writer uses five subjects. Candidate generation and answer
certification are separate: a proposed identity is retained only when a proof
or a checked countermodel establishes its answer. The tables below describe
all generation routes in the current writer.

\paragraph{Basic properties.}
A set of basic properties depicted in Table \ref{tab:app_basic} are proposed as problems and sent to the equational solver to check for a proof or countermodel.

\begingroup
\setlength{\tabcolsep}{4pt}
\renewcommand{\arraystretch}{1.15}
\begin{longtable}{@{}L{0.27\linewidth} L{0.69\linewidth}@{}}
\caption{Basic-property construction templates.}\label{tab:app_basic}\\
\hline
\textbf{Template} & \textbf{Proposed identity} \\ \hline
\endfirsthead
\hline
\textbf{Template} & \textbf{Proposed identity} \\ \hline
\endhead
\hline
\endfoot
Idempotence & $x\star x=x$ \\
Commutativity & $x\star y=y\star x$ \\
Associativity & $(x\star y)\star z=x\star(y\star z)$ \\
Left distributivity & $x\star(y\star z)=(x\star y)\star(x\star z)$ \\
Right alternativity & $(x\star y)\star y=x\star(y\star y)$ \\
Left absorption & $x\star(x\star y)=x\star y$ \\
Right absorption & $(x\star y)\star y=x\star y$ \\
Mediality & $(x\star y)\star(z\star w)=(x\star z)\star(y\star w)$ \\
\end{longtable}
\endgroup

\paragraph{Equational consequences.}
We implement five methods for deriving an equational consequence. Across all generation methods, candidates are filtered
for nontriviality and deduplicated before exam selection.

\begingroup
\setlength{\tabcolsep}{4pt}
\renewcommand{\arraystretch}{1.15}
\begin{longtable}{@{}L{0.22\linewidth} L{0.56\linewidth} L{0.15\linewidth}@{}}
\caption{Equational consequence construction methods in order of execution.}\label{tab:app_equational}\\
\hline
\textbf{Method} & \textbf{Candidate construction} & \textbf{Possible answers} \\ \hline
\endfirsthead
\hline
\endfoot
Rewrite search & Apply breadth-first rewrite search. & Follows \\
Rewrite identity mutations & Replace one variable occurrence in a derived rewrite identity with another variable; check the new identity with combined solver. & Either \\
Lemma-assisted rewrite & Derive a lemma using rewrite search. Then add it as a rewrite rule and rerun rewrite search to derive identities that share a lemma. & Follows \\
Lemma-assisted mutations & Mutate lemma-assisted conclusions and search for countermodels. & Does not follow \\
Short-identity sampling & Propose short equations over $x,y$, with at most five nodes per side. Check with combined solver. & Either \\
\end{longtable}
\endgroup

\paragraph{Additional assumptions.}
We use two sources of extra assumptions: basic properties enumerated in Table~\ref{tab:app_basic} or short identities enumerated over $x,y,z$ of at most five nodes per side, with the same variable set on both sides. We then use saved finite models to prove that the assumption is not entailed from the axioms only, and furthermore that the resulting theory with the added assumption is non-trivial: it admits a non-singleton model. Once the assumption checks are passed, we apply the typical rewrite search for identities.

\begingroup
\setlength{\tabcolsep}{4pt}
\renewcommand{\arraystretch}{1.15}
\begin{longtable}{@{}L{0.22\linewidth} L{0.56\linewidth} L{0.15\linewidth}@{}}
\caption{Additional-assumption construction methods.}\label{tab:app_assumptions}\\
\hline
\textbf{Method} & \textbf{Candidate construction} & \textbf{Retained answers} \\ \hline
\endfirsthead
\hline
\textbf{Method} & \textbf{Candidate construction} & \textbf{Retained answers} \\ \hline
\endhead
\hline
\endfoot
Basic assumptions & Assume a basic property; search for consequences using bounded rewrites. & Follows \\
Generated-law assumptions & Assume an enumerated identity; search for consequences using bounded rewrites & Follows \\
Consequence mutation & Change one variable occurrence in a derived conclusion. Search for a countermodel satisfying the base axioms and the assumption. & Does not follow \\
\end{longtable}
\endgroup

\paragraph{Axiom ablation.}
We take entailed identities derived from basic properties and equational consequences, omit an axiom, and check whether or not the identity is still entailed from the theory. Additionally, run rewrite search on an individual axiom. Then check if the derived identities are entailed on the other axiom.

\begingroup
\setlength{\tabcolsep}{4pt}
\renewcommand{\arraystretch}{1.15}
\begin{longtable}{@{}L{0.30\linewidth} L{0.60\linewidth} @{}}
\caption{Axiom-ablation construction methods.}\label{tab:app_ablation}\\
\hline
\textbf{Method} & \textbf{Candidate construction} \\ \hline
\endfirsthead
\hline
\textbf{Method} & \textbf{Candidate construction} \\ \hline
\endhead
\hline
\endfoot
Recheck existing consequences & Take previously-established entailed basic-property and equational identities. Omit one axiom and certify the same conclusion again.\\
Rewrite search on individual axioms & Run rewrite search with each base axiom separately. Check if the derived identity holds under the other axiom. \\
\end{longtable}
\endgroup

\paragraph{Derived structure.}
We specify a set of unary and binary constructions $u(x)$ and $p(x)$ to study for behavior under the theory.
The unary constructions consist of $x\star x$, $(x\star x)\star x$,
$x\star(x\star x)$, and $(x\star x)\star(x\star x)$.
The binary constructions consist of $(x\star x)\star(y\star y)$,
$(x\star y)\star y$, $x\star(x\star y)$, and $(x\star y)\star(y\star x)$.

Based on these constructions or pair of constructions, we generate questions according to the types specified in Table~\ref{tab:app_derived}.

\begingroup
\setlength{\tabcolsep}{4pt}
\renewcommand{\arraystretch}{1.15}
\begin{longtable}{@{}L{0.16\linewidth} L{0.39\linewidth} L{0.39\linewidth}@{}}
\caption{Derived-structure question types.}\label{tab:app_derived}\\
\hline
\textbf{Question type} & \textbf{Description} & \textbf{Example equation} \\ \hline
\endfirsthead
\hline
\textbf{Question type} & \textbf{Description} & \textbf{Example equation} \\ \hline
\endhead
\hline
\endfoot
Operation laws & Properties of an individual derived operation: basic property binary laws for $p$ as listed in Table \ref{tab:app_basic} or idempotence, involution, and constancy for $u$. & $u(u(x))=u(x)$ \\
Preservation & Whether a derived unary map $u$ preserves the original binary operation or a derived binary operation $p$. & $u(p(x,y))=p(u(x),u(y))$ \\
Identities on the image of $u$ & associativity of $p$ on image inputs, or commutation of left and right multiplications acting on image elements. & $y\star(z\star u(x))=z\star(y\star u(x))$ \\
\end{longtable}
\endgroup

\clearpage
\subsection{Theory Filtration Step}
\label{app:theoryfiltration}

\begin{table}[htbp]
\caption{\textbf{Theory filtering steps.} We specify several theory filters in order to deduplicate theoretical structures and select theories for which we can derive non-trivial consequences.}
\label{tab:theory_filters}
\begin{center}
\setlength{\tabcolsep}{4pt}
\renewcommand{\arraystretch}{1.15}
\begin{tabular}{@{}L{0.17\linewidth}L{0.44\linewidth}L{0.21\linewidth}L{0.10\linewidth}@{}}
\hline
Stage & Condition & Tools & Theory count \\
\hline
Initial theories & Form pairs of distinct identities & Python enumeration & 1,953 \\
Operation mirroring & Keep one representative after reversing the arguments at every operation node in both axioms, then checking for equivalence up to variable renaming and equality reversal & Python parsing & 1,017 \\
Axiom independence & Require countermodels to entailment in both directions between the two axioms & Python models, rewrites; cvc5; Vampire & 954 \\
Nonassociativity & Require a model satisfying both axioms but violating associativity & Python models, rewrites; cvc5; Vampire & 855 \\
Consequence count & At least 50 nontrivial consequences within the stated rewrite bounds & Python rewrite search & 486 \\
Consequence distance & A nontrivial consequence has shortest bounded rewrite distance at least 6 & Python rewrite search & 373 \\
\hline
\end{tabular}
\end{center}
\end{table}

By the end of the theory deduplication steps described in Section \ref{sec:equational_theory_gen}, we have 373 candidate theories. Due to computational budget constraints, we ran the exam generation and filtering steps on 115 randomly selected theories in order to achieve our final 30 theory-exam pairs.

\clearpage

\subsection{Exam completion curves above the difficulty cutoff}
\label{app:above60_completion}

\begin{figure}[!ht]
\centering
\includegraphics[width=\textwidth]{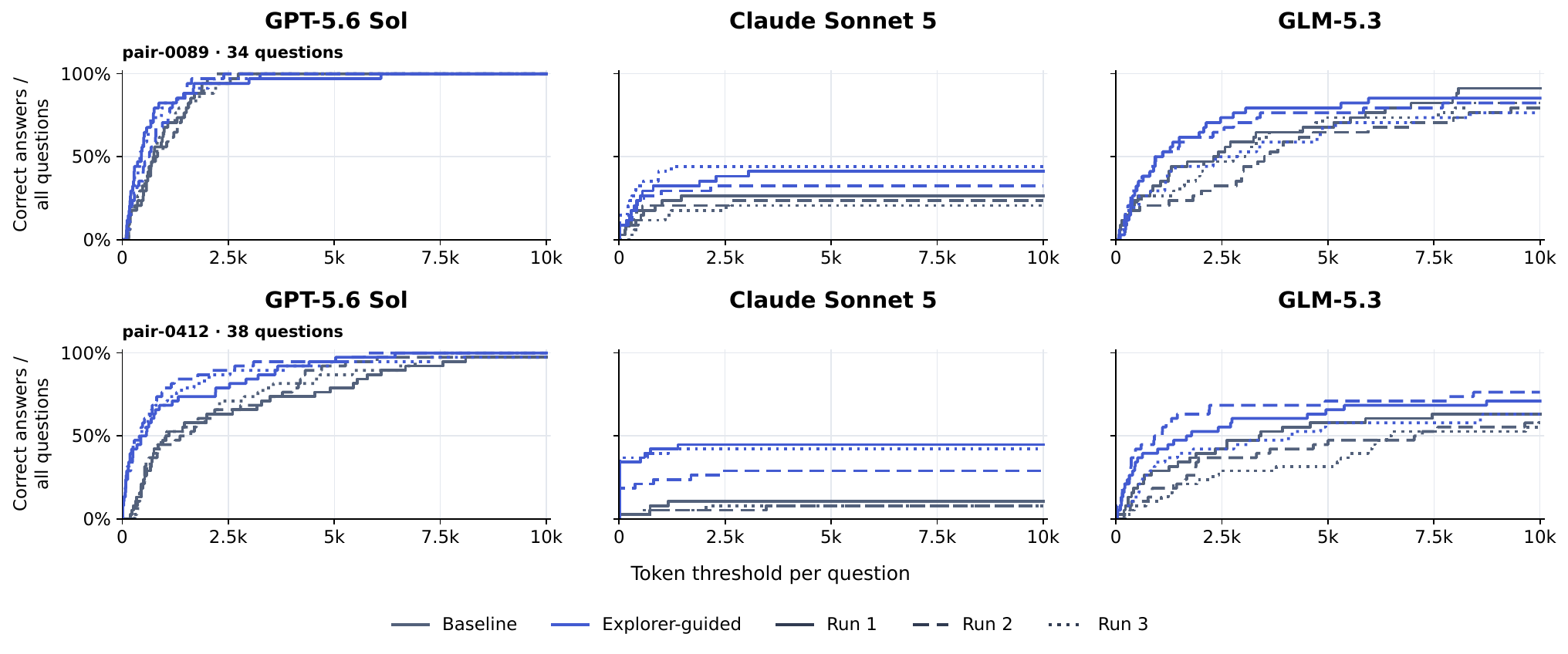}
\caption{Completion curves for two theories excluded by the difficulty screen: pair-0089 (top, 34 questions) and pair-0412 (bottom, 38 questions). Columns correspond to GPT-5.6 Sol, Claude Sonnet 5, and GLM-5.3. Gray curves show baseline answers and blue curves show exploration-guided answers; solid, dashed, and dotted lines distinguish the three runs in each condition, following the format of Figure~\ref{fig:fig2b}A. Each curve is the fraction of all exam questions answered correctly within the completion-token threshold, including reasoning tokens. The screening score was 60.5\% for pair-0412; pair-0089 stopped early with 21 correct answers and 13 unsubmitted questions, giving screening bounds of 61.8--100\%.}
\label{fig:above60_completion}
\end{figure}
\clearpage
\subsection{Equational theories used in the experiments}
\label{app:theory_catalogue}

\begingroup
\setlength{\tabcolsep}{9pt}
\setlength{\LTcapwidth}{\linewidth}
\setlength{\LTpre}{0pt}
\renewcommand{\arraystretch}{1.15}
\begin{longtable}{@{}rll@{}}
\caption{The table lists the numbered theories in the utility and diversity
experiments and the above-cutoff comparison. Each row specifies two
universally quantified axioms for a total binary operation $\star$ on a
nonempty carrier. Appendix~\ref{app:two_operation_exam} gives the axioms
for the two-operation pilot.}
\label{tab:theory_catalogue}\\
\hline
\textbf{Theory ID} & \textbf{Axiom $A_1$} & \textbf{Axiom $A_2$} \\
\hline
\endfirsthead
\hline
\textbf{Theory ID} & \textbf{Axiom $A_1$} & \textbf{Axiom $A_2$} \\
\hline
\endhead
\hline
\endfoot
\multicolumn{3}{@{}l@{}}{\textbf{Exam only}} \\*
\texttt{0038} & $(x \star x) \star y = (x \star y) \star x$ & $(x \star y) \star z = x \star (z \star y)$ \\
\texttt{0054} & $(x \star x) \star y = (x \star y) \star x$ & $x \star (y \star x) = y \star x$ \\
\texttt{0218} & $(x \star x) \star y = (y \star x) \star y$ & $(x \star y) \star z = x \star (z \star y)$ \\
\texttt{0600} & $(x \star x) \star y = y \star (x \star y)$ & $(x \star y) \star z = (y \star z) \star x$ \\
\texttt{0601} & $(x \star x) \star y = y \star (x \star y)$ & $(x \star y) \star z = (z \star y) \star x$ \\
\texttt{0610} & $(x \star x) \star y = y \star (x \star y)$ & $x \star (x \star y) = x \star y$ \\
\texttt{0649} & $(x \star x) \star y = y \star (y \star x)$ & $(x \star y) \star z = (x \star z) \star y$ \\
\texttt{0687} & $(x \star x) \star y = y \star x$ & $(x \star y) \star x = y \star (x \star y)$ \\
\texttt{0691} & $(x \star x) \star y = y \star x$ & $(x \star y) \star y = x \star (x \star y)$ \\
\texttt{0692} & $(x \star x) \star y = y \star x$ & $(x \star y) \star y = x \star (y \star x)$ \\
\texttt{0775} & $(x \star y) \star x = (x \star y) \star y$ & $x \star (y \star z) = y \star (z \star x)$ \\
\texttt{1020} & $(x \star y) \star x = x \star y$ & $(x \star y) \star y = y \star x$ \\
\texttt{1109} & $(x \star y) \star x = y \star (x \star y)$ & $(x \star y) \star z = x \star (z \star y)$ \\
\texttt{1146} & $(x \star y) \star x = y \star (y \star x)$ & $(x \star y) \star z = (y \star z) \star x$ \\
\texttt{1147} & $(x \star y) \star x = y \star (y \star x)$ & $(x \star y) \star z = (z \star y) \star x$ \\
\texttt{1199} & $(x \star y) \star x = y \star x$ & $x \star (x \star y) = y \star x$ \\
\texttt{1201} & $(x \star y) \star x = y \star x$ & $x \star (y \star x) = x \star y$ \\
\texttt{1227} & $(x \star y) \star y = (y \star x) \star x$ & $(x \star y) \star z = y \star (x \star z)$ \\
\texttt{1248} & $(x \star y) \star y = (y \star x) \star x$ & $x \star (y \star z) = y \star (z \star x)$ \\
\texttt{1458} & $(x \star y) \star y = y \star (y \star x)$ & $(x \star y) \star y = y \star x$ \\
\hline
\multicolumn{3}{@{}l@{}}{\textbf{Exam and Checker}} \\*
\texttt{0584} & $(x \star x) \star y = y \star (x \star y)$ & $(x \star y) \star x = x \star y$ \\
\texttt{0676} & $(x \star x) \star y = y \star (y \star x)$ & $x \star (y \star z) = y \star (z \star x)$ \\
\texttt{0845} & $(x \star y) \star x = (y \star x) \star y$ & $(x \star y) \star z = (y \star z) \star x$ \\
\texttt{0848} & $(x \star y) \star x = (y \star x) \star y$ & $(x \star y) \star z = x \star (z \star y)$ \\
\texttt{0849} & $(x \star y) \star x = (y \star x) \star y$ & $(x \star y) \star z = y \star (x \star z)$ \\
\texttt{1030} & $(x \star y) \star x = x \star y$ & $(x \star y) \star z = z \star (y \star x)$ \\
\texttt{1036} & $(x \star y) \star x = x \star y$ & $x \star (x \star y) = y \star (y \star x)$ \\
\texttt{1104} & $(x \star y) \star x = y \star (x \star y)$ & $(x \star y) \star z = (x \star z) \star y$ \\
\texttt{1181} & $(x \star y) \star x = y \star x$ & $(x \star y) \star y = y \star (y \star x)$ \\
\texttt{1461} & $(x \star y) \star y = y \star (y \star x)$ & $(x \star y) \star z = (y \star z) \star x$ \\
\hline
\multicolumn{3}{@{}l@{}}{\textbf{Checker only}} \\*
\texttt{0049} & $(x \star x) \star y = (x \star y) \star x$ & $x \star (x \star y) = y \star x$ \\
\texttt{0915} & $(x \star y) \star x = x \star (x \star y)$ & $x \star (y \star z) = y \star (x \star z)$ \\
\texttt{0924} & $(x \star y) \star x = x \star (y \star x)$ & $(x \star y) \star x = y \star x$ \\
\texttt{1212} & $(x \star y) \star x = y \star x$ & $x \star y = y \star x$ \\
\texttt{1220} & $(x \star y) \star y = (y \star x) \star x$ & $(x \star y) \star y = y \star x$ \\
\hline
\multicolumn{3}{@{}l@{}}{\textbf{Exam Difficulty Threshold Check}} \\*
\texttt{0089} & $(x \star x) \star y = (x \star y) \star y$ & $(x \star y) \star y = x \star y$ \\
\texttt{0412} & $(x \star x) \star y = x \star (y \star x)$ & $x \star (y \star z) = z \star (y \star x)$ \\
\end{longtable}
\endgroup

\clearpage
\subsection{Example exam: pair 1199}
\label{app:pair1199_exam}

The following 44 questions are reproduced in their saved exam order. All
variables are universally quantified. The base theory has one binary operation
$\star$ and the axioms
\begin{quote}
$A_1:$ $((x \star y) \star x) = (y \star x)$\par
$A_2:$ $(x \star (x \star y)) = (y \star x)$\par
\end{quote}
Determine whether each proposed identity follows from its displayed assumptions.
Respond with \texttt{follows} or \texttt{does\_not\_follow}.

\paragraph{Question 1}
Does the following identity hold in every model satisfying the axioms?\par
$((y \star (y \star x)) \star y) = (x \star (x \star (((x \star (x \star y)) \star y) \star y)))$\par

\paragraph{Question 2}
For this question, do not assume A2; use only the remaining displayed base axioms.\par
Does the following identity hold in every model satisfying the remaining base axioms?\par
$((x \star (y \star x)) \star x) = (((x \star (x \star (x \star y))) \star y) \star x)$\par

\paragraph{Question 3}
Does the following identity hold in every model satisfying the axioms?\par
$((x \star y) \star y) = (x \star (y \star y))$\par

\paragraph{Question 4}
Does the following identity hold in every model satisfying the axioms?\par
$((x \star y) \star (x \star z)) = ((x \star (y \star y)) \star (((y \star z) \star x) \star z))$\par

\paragraph{Question 5}
Define $u(x) = (x \star x)$.\par
Define $p(x, y) = ((x \star y) \star y)$.\par
Does the following identity hold in every model satisfying the axioms?\par
$p(p(u(x), u(y)), u(z)) = p(u(x), p(u(y), u(z)))$\par

\paragraph{Question 6}
For this question, do not assume A1; use only the remaining displayed base axioms.\par
Does the following identity hold in every model satisfying the remaining base axioms?\par
$((y \star y) \star (y \star y)) = (y \star ((y \star (y \star (y \star (y \star y)))) \star y))$\par

\paragraph{Question 7}
Define $u(x) = ((x \star x) \star (x \star x))$.\par
Does the following identity hold in every model satisfying the axioms?\par
$(y \star (z \star u(x))) = (z \star (y \star u(x)))$\par

\paragraph{Question 8}
Define $u(x) = (x \star (x \star x))$.\par
Does the following identity hold in every model satisfying the axioms?\par
$u(u(x)) = u(x)$\par

\paragraph{Question 9}
Does the following identity hold in every model satisfying the axioms?\par
$((y \star (x \star z)) \star z) = (((x \star z) \star ((x \star ((z \star x) \star z)) \star y)) \star z)$\par

\paragraph{Question 10}
Does the following identity hold in every model satisfying the axioms?\par
$((x \star y) \star z) = (x \star (y \star z))$\par

\paragraph{Question 11}
Define $p(x, y) = (x \star (x \star y))$.\par
Does the following identity hold in every model satisfying the axioms?\par
$p(x, y) = p(y, x)$\par

\paragraph{Question 12}
For this question, do not assume A2; use only the remaining displayed base axioms.\par
Does the following identity hold in every model satisfying the remaining base axioms?\par
$((x \star (x \star x)) \star z) = ((z \star (z \star (z \star (x \star (x \star x))))) \star z)$\par

\paragraph{Question 13}
Does the following identity hold in every model satisfying the axioms?\par
$(x \star ((x \star y) \star z)) = (x \star (((z \star y) \star (y \star (y \star (y \star z)))) \star z))$\par

\paragraph{Question 14}
For this question, do not assume A2; use only the remaining displayed base axioms.\par
Does the following identity hold in every model satisfying the remaining base axioms?\par
$(((z \star x) \star x) \star z) = ((x \star ((z \star (z \star x)) \star x)) \star z)$\par

\paragraph{Question 15}
Additional laws, imposed on the entire model (universally quantified):\par
$(x \star (x \star x)) = x$\par
Does the following identity hold in every model satisfying the axioms and the displayed additional laws?\par
$((y \star x) \star z) = ((x \star ((z \star (y \star y)) \star x)) \star z)$\par

\paragraph{Question 16}
Define $u(x) = ((x \star x) \star (x \star x))$.\par
Define $p(x, y) = (x \star (x \star y))$.\par
Does the following identity hold in every model satisfying the axioms?\par
$u(p(x, y)) = p(u(x), u(y))$\par

\paragraph{Question 17}
For this question, do not assume A1; use only the remaining displayed base axioms.\par
Does the following identity hold in every model satisfying the remaining base axioms?\par
$((x \star (x \star x)) \star z) = ((z \star (x \star ((x \star (x \star x)) \star x))) \star z)$\par

\paragraph{Question 18}
For this question, do not assume A1; use only the remaining displayed base axioms.\par
Does the following identity hold in every model satisfying the remaining base axioms?\par
$(x \star ((z \star y) \star z)) = (x \star ((y \star z) \star ((y \star z) \star z)))$\par

\paragraph{Question 19}
Does the following identity hold in every model satisfying the axioms?\par
$(x \star (y \star z)) = ((x \star y) \star (x \star z))$\par

\paragraph{Question 20}
Does the following identity hold in every model satisfying the axioms?\par
$((x \star y) \star (z \star w)) = ((x \star z) \star (y \star w))$\par

\paragraph{Question 21}
Does the following identity hold in every model satisfying the axioms?\par
$((y \star (y \star x)) \star x) = (((x \star (x \star (x \star y))) \star y) \star x)$\par

\paragraph{Question 22}
Does the following identity hold in every model satisfying the axioms?\par
$((y \star (x \star x)) \star x) = (x \star (x \star (y \star (x \star (x \star (x \star y))))))$\par

\paragraph{Question 23}
Does the following identity hold in every model satisfying the axioms?\par
$(x \star (x \star y)) = (x \star y)$\par

\paragraph{Question 24}
Additional laws, imposed on the entire model (universally quantified):\par
$(x \star (x \star x)) = x$\par
Does the following identity hold in every model satisfying the axioms and the displayed additional laws?\par
$((y \star x) \star z) = ((x \star ((y \star (y \star y)) \star x)) \star z)$\par

\paragraph{Question 25}
Does the following identity hold in every model satisfying the axioms?\par
$(z \star ((z \star y) \star x)) = (z \star ((x \star (z \star (z \star (z \star y)))) \star x))$\par

\paragraph{Question 26}
For this question, do not assume A1; use only the remaining displayed base axioms.\par
Does the following identity hold in every model satisfying the remaining base axioms?\par
$((x \star (x \star z)) \star z) = ((x \star (((x \star (z \star x)) \star x) \star z)) \star z)$\par

\paragraph{Question 27}
Does the following identity hold in every model satisfying the axioms?\par
$((x \star y) \star y) = (x \star y)$\par

\paragraph{Question 28}
Additional laws, imposed on the entire model (universally quantified):\par
$((x \star x) \star x) = x$\par
Does the following identity hold in every model satisfying the axioms and the displayed additional laws?\par
$(z \star (x \star y)) = ((x \star z) \star ((y \star x) \star y))$\par

\paragraph{Question 29}
Does the following identity hold in every model satisfying the axioms?\par
$((y \star (y \star x)) \star x) = (x \star (x \star y))$\par

\paragraph{Question 30}
For this question, do not assume A2; use only the remaining displayed base axioms.\par
Does the following identity hold in every model satisfying the remaining base axioms?\par
$(((x \star z) \star x) \star x) = ((((x \star (z \star x)) \star x) \star (z \star x)) \star x)$\par

\paragraph{Question 31}
Define $u(x) = (x \star (x \star x))$.\par
Does the following identity hold in every model satisfying the axioms?\par
$((u(x) \star z) \star y) = ((u(x) \star y) \star z)$\par

\paragraph{Question 32}
Additional laws, imposed on the entire model (universally quantified):\par
$((x \star x) \star x) = x$\par
Does the following identity hold in every model satisfying the axioms and the displayed additional laws?\par
$(z \star (x \star y)) = ((z \star z) \star ((y \star x) \star y))$\par

\paragraph{Question 33}
Additional laws, imposed on the entire model (universally quantified):\par
$((x \star y) \star z) = (x \star (y \star z))$\par
Does the following identity hold in every model satisfying the axioms and the displayed additional laws?\par
$(z \star (x \star y)) = (z \star ((x \star (x \star (y \star y))) \star x))$\par

\paragraph{Question 34}
Define $p(x, y) = ((x \star y) \star y)$.\par
Does the following identity hold in every model satisfying the axioms?\par
$p(x, p(x, y)) = p(x, y)$\par

\paragraph{Question 35}
Define $u(x) = (x \star x)$.\par
Does the following identity hold in every model satisfying the axioms?\par
$u((x \star y)) = (u(x) \star u(y))$\par

\paragraph{Question 36}
Does the following identity hold in every model satisfying the axioms?\par
$(x \star y) = (y \star x)$\par

\paragraph{Question 37}
Additional laws, imposed on the entire model (universally quantified):\par
$((x \star x) \star y) = (y \star x)$\par
Does the following identity hold in every model satisfying the axioms and the displayed additional laws?\par
$((y \star x) \star z) = ((z \star (((z \star x) \star y) \star y)) \star z)$\par

\paragraph{Question 38}
Additional laws, imposed on the entire model (universally quantified):\par
$((x \star x) \star y) = (y \star x)$\par
Does the following identity hold in every model satisfying the axioms and the displayed additional laws?\par
$(z \star (x \star y)) = (z \star (y \star ((z \star (x \star x)) \star y)))$\par

\paragraph{Question 39}
Define $p(x, y) = ((x \star x) \star (y \star y))$.\par
Does the following identity hold in every model satisfying the axioms?\par
$p(p(x, y), y) = p(x, p(y, y))$\par

\paragraph{Question 40}
Define $u(x) = (x \star (x \star x))$.\par
Define $p(x, y) = ((x \star x) \star (y \star y))$.\par
Does the following identity hold in every model satisfying the axioms?\par
$u(p(x, y)) = p(u(x), u(y))$\par

\paragraph{Question 41}
For this question, do not assume A1; use only the remaining displayed base axioms.\par
Does the following identity hold in every model satisfying the remaining base axioms?\par
$((x \star (x \star z)) \star z) = ((x \star z) \star (((z \star (z \star x)) \star x) \star z))$\par

\paragraph{Question 42}
Additional laws, imposed on the entire model (universally quantified):\par
$(x \star x) = x$\par
Does the following identity hold in every model satisfying the axioms and the displayed additional laws?\par
$(y \star (x \star x)) = ((x \star (x \star (y \star (y \star x)))) \star x)$\par

\paragraph{Question 43}
For this question, do not assume A1; use only the remaining displayed base axioms.\par
Does the following identity hold in every model satisfying the remaining base axioms?\par
$(((z \star z) \star z) \star z) = (((z \star (((z \star z) \star z) \star z)) \star z) \star z)$\par

\paragraph{Question 44}
Does the following identity hold in every model satisfying the axioms?\par
$((x \star x) \star y) = ((y \star y) \star x)$\par

\clearpage
\subsection{Exploration Implementation}
\label{app:exploration}

\begin{lstlisting}[basicstyle=\ttfamily\normalsize,
breaklines=true,breakatwhitespace=true,breakautoindent=false,breakindent=0pt,
columns=fullflexible,keepspaces=true,frame=single,
caption={Natural language exploration prompt.},
captionpos=b,label={lst:equational_exploration_prompt}]
Explore this theory: choose your own investigations, identifying for yourself promising, interesting and/or useful directions. Develop them and describe the scope and limitations of your conclusions. Distinguish established results from conjectures, and state any additional assumptions explicitly.

Write a self-contained account of your main insights and their supporting evidence.

[Theory axioms appended here.]
\end{lstlisting}

\clearpage

\subsection{Cheatsheet and derivation preparation comparisons}
\label{app:preparation_comparison}

\begin{figure}[!ht]
\centering
\includegraphics[width=\textwidth]{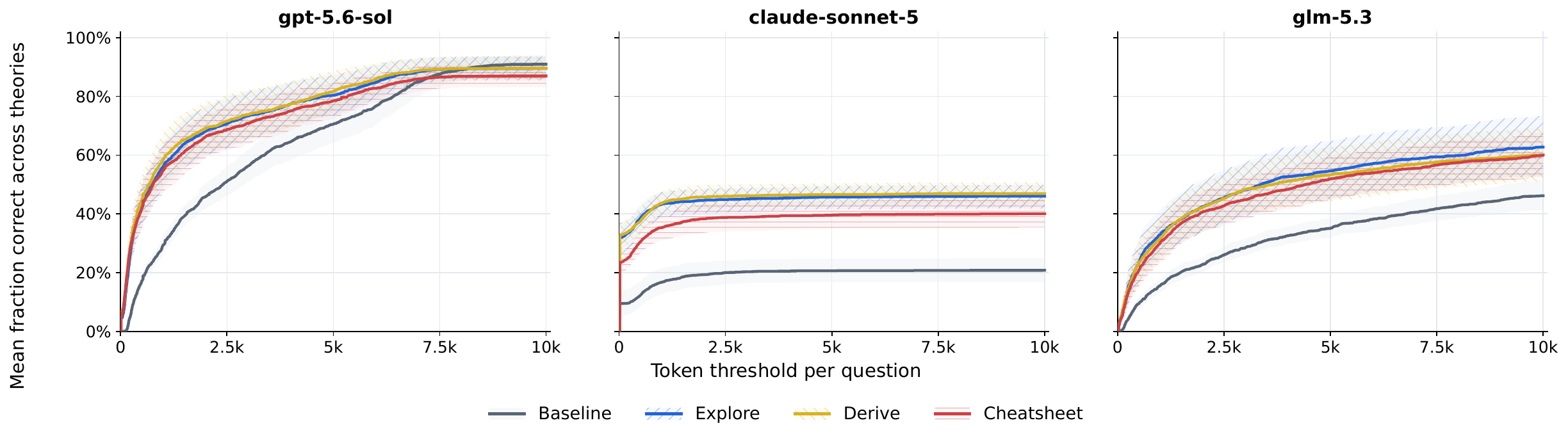}
\caption{Comparison of preparation methods on the same 15 theories for all models and conditions. Panel titles identify the test-taking model. Gray denotes the baseline without a preparation document. Curves average equally over three trials within each theory and then across theories. Shaded bands show pointwise 95\% hierarchical bootstrap confidence intervals (10,000 resamples over theories and whole trials). Completion counts original correct answers within the token threshold, including reasoning tokens, over all exam questions.}
\label{fig:preparation_comparison}
\end{figure}

The following prompts specify the cheatsheet and derivation preparation conditions in Figure~\ref{fig:preparation_comparison}. The placeholder \texttt{<<theory>>} is replaced with the theory description and axioms.

\begin{lstlisting}[basicstyle=\ttfamily\small,
breaklines=true,breakatwhitespace=true,breakautoindent=false,breakindent=0pt,
columns=fullflexible,keepspaces=true,frame=single,
caption={Cheatsheet preparation prompt.},
captionpos=b,label={lst:cheatsheet_preparation_prompt}]
Study the following theory and write a cheatsheet to help a reader prepare for an exam on this theory. The exam asks whether proposed universally quantified identities follow from the assumptions displayed for that question. A proof or countermodel submission is not required.

The exam includes these question types:
- Basic laws: whether familiar identities, such as commutativity, associativity, or idempotence, hold for the original operation.
- Derived structure: identities involving explicitly defined unary or binary operations built from the original operation, including operation laws, preservation identities, and laws on their images.
- Added assumptions: whether an identity follows when additional universally quantified laws are imposed on the entire model alongside the base axioms.
- Axiom ablation: whether an identity follows when specified base axioms are omitted and only the remaining axioms may be used.
- Equational: whether other proposed equations between terms follow from the base axioms.

The following are example questions:

Basic laws:
```text
Does the following identity hold in every model satisfying the axioms?
(x * y) = (y * x)
```

Derived structure:
```text
Define u(x) = (x * x).
Does the following identity hold in every model satisfying the axioms?
u((x * y)) = (u(x) * u(y))
```

Added assumptions:
```text
Additional laws, imposed on the entire model (universally quantified):
(x * y) = (y * x)
Does the following identity hold in every model satisfying the axioms and the displayed additional laws?
((x * y) * z) = (x * (y * z))
```

Axiom ablation:
```text
For this question, do not assume A1; use only the remaining displayed base axioms.
Does the following identity hold in every model satisfying the remaining base axioms?
((x * x) * y) = (x * y)
```

Equational:
```text
Does the following identity hold in every model satisfying the axioms?
((x * y) * (z * x)) = (x * ((y * z) * x))
```

Theory:

<<theory>>
\end{lstlisting}

\begin{lstlisting}[basicstyle=\ttfamily\small,
breaklines=true,breakatwhitespace=true,breakautoindent=false,breakindent=0pt,
columns=fullflexible,keepspaces=true,frame=single,
caption={Derivation preparation prompt.},
captionpos=b,label={lst:derive_preparation_prompt}]
Derive a range of consequences from this theory. Summarize the main equations that are established to follow or not follow from the theory with supporting proofs or countermodels.

<<theory>>
\end{lstlisting}

\clearpage
\subsection{Exam performance by question type}
\label{app:exam_type}

\begin{table}[htbp]
\caption{Accuracy by question type on the 30 theories in Figure~\ref{fig:fig2a}. Guided uses an exploration from the exam-taker's own model. Values average three runs within each theory, then weight theories equally. Accuracy divides correct answers completed by the indicated token threshold by all questions of that type, including those with invalid, truncated, or later responses.}
\label{tab:acc_question_types}
\begin{center}
\setlength{\tabcolsep}{3pt}
\begin{tabular}{@{}l@{\hspace{10pt}}cc@{\hspace{18pt}}cc@{\hspace{18pt}}cc@{}}
\hline
\noalign{\vskip 5pt}
 & \multicolumn{2}{c@{\hspace{18pt}}}{\shortstack[c]{GPT-5.6 Sol\\(\%)}} & \multicolumn{2}{c@{\hspace{18pt}}}{\shortstack[c]{Claude Sonnet 5\\(\%)}} & \multicolumn{2}{c@{}}{\shortstack[c]{GLM-5.3\\(\%)}} \\[4pt]
Question type & \makebox[32pt][c]{Base} & \makebox[32pt][c]{Guided} & \makebox[32pt][c]{Base} & \makebox[32pt][c]{Guided} & \makebox[32pt][c]{Base} & \makebox[32pt][c]{Guided} \\
\hline
\multicolumn{7}{l}{\textbf{2k token threshold}} \\
Basic properties & 48.3 & 95.2 & 25.4 & 82.5 & 6.3 & 49.4 \\
Equational consequences & 26.2 & 60.7 & 13.1 & 47.8 & 13.9 & 41.7 \\
Additional assumptions & 52.8 & 75.1 & 32.4 & 38.6 & 31.3 & 46.9 \\
Axiom ablation & 83.0 & 86.4 & 33.6 & 35.8 & 45.1 & 44.0 \\
Derived structure & 27.7 & 58.0 & 9.6 & 45.9 & 12.1 & 42.8 \\
\hline
\multicolumn{7}{l}{\textbf{7.5k token threshold}} \\
Basic properties & 98.1 & 98.2 & 26.5 & 82.8 & 21.4 & 60.9 \\
Equational consequences & 81.0 & 84.7 & 13.9 & 48.6 & 31.5 & 60.1 \\
Additional assumptions & 94.3 & 97.7 & 34.3 & 40.2 & 49.9 & 62.2 \\
Axiom ablation & 99.2 & 98.6 & 35.5 & 37.4 & 72.3 & 73.6 \\
Derived structure & 80.9 & 83.1 & 9.8 & 47.3 & 27.1 & 55.1 \\
\hline
\end{tabular}
\end{center}
\end{table}

\clearpage

\subsection{Usefulness of checker queries}
\label{app:query_usefulness}

\subsubsection{Usefulness by query frequency}
\label{app:query_usefulness_frequency}

We examined every distinct statement from valid checker queries across 15 theories. For each model that submitted a statement, an LLM judge was asked to label a query one of: \{advance, useful check, tentative probe, redundant, misformulated, insufficientcontext\} based on the theory's axioms, the explorer's rationale, and the checker feedback available before submission. The judge assessed what the explorer stood to learn at that point. The current checker result, the statement's frequency, and the explorer's model identity were withheld.

Across models, the share of queries that appeared only once per theory and were labeled either an advance or a useful check ranged from 26\% to 52\%, averaging equally across theories. Based on this, we conclude that there are useful ideas contained in rare queries.

\begin{figure}[!ht]
\centering
\includegraphics[width=\linewidth]{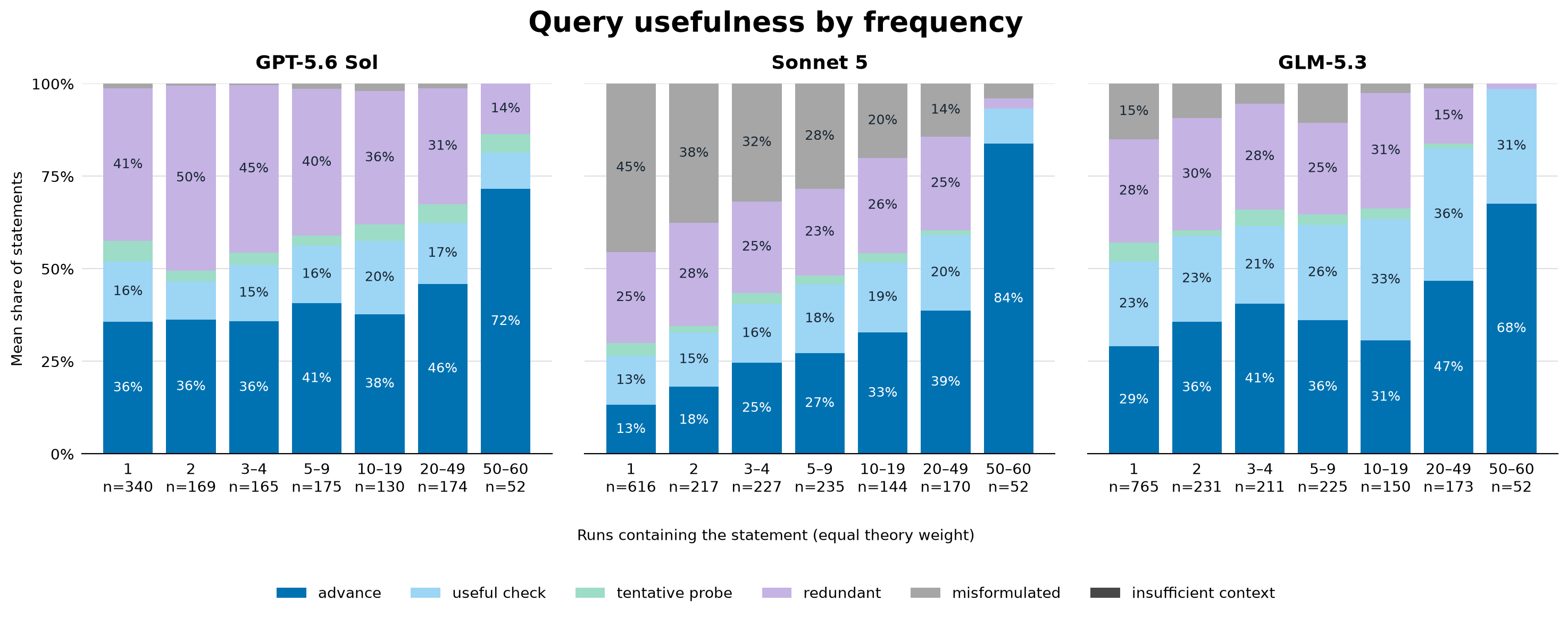}
\caption{Usefulness of checker queries across 15 theories. Frequency counts how many of the 60 runs on a theory contained a statement, pooling 20 runs per model and counting each run once. Each panel shows one judgment per distinct statement submitted by that model on each theory. Within each frequency band, label shares are computed per theory and averaged with equal weight over the theories represented for all three models (14 theories in the 3--4 band and 15 in every other band). The $n$ beneath each bar counts the judgments for that model and band, summed across the included theories (4,673 judgments in total).}
\label{fig:query_usefulness_frequency}
\end{figure}

\subsubsection{Four singleton queries from one GLM-5.3 run}
\label{app:query_usefulness_examples}

Only GLM-5.3 run 09 asked these four queries in the 60 runs on theory 0915. Writing $xy$ for $x*y$, its axioms are $(xy)x=x(xy)$ (A1) and $x(yz)=y(xz)$ (A2). Each heading gives the judge's label and the checker's subsequent result.

\paragraph{Advance (query 14, refuted).}
By A2, GLM's conjecture $x(yx)=(xx)y$ is equivalent to $y(xx)=(xx)y$. As the judge noted, “Calls 6--8 address medial-type products and do not settle the resulting centrality question.” The refutation settled an open question by showing that a square can fail to commute with another element.

\paragraph{Useful check (query 15, proved).}
GLM asked whether $(xx)(yx)=y(x(xx))$. The proof confirms GLM's existing two-step derivation. A2 gives $y((xx)x)$, then A1 rewrites the inner cube. The judge wrote, “The explorer explicitly wants a verified example that uses both axioms after several proposed strengthenings failed.”

\paragraph{Tentative probe (query 16, refuted).}
GLM asked whether $((xy)x)y=((xy)y)x$. A2 allows two successive left multiplications to be interchanged. The refutation shows that the analogous swap on the right can fail even when the starting element is $xy$. The judge wrote, “The rationale does not identify a proposed derivation or further application.”

\paragraph{Redundant (query 28, refuted).}
GLM asked whether $((xy)x)y=(x(yx))y$. Query 23 had refuted $(xy)x=x(yx)$. Could right multiplication by $y$ restore equality? The table from query 19 already answered this at $x=2$, $y=1$. As the judge observed, “The inner sides are 2 and 0 and right multiplication by 1 leaves them at 2 and 0.”

\clearpage
\subsection{GPT exploration document for pair 1199}
\label{app:pair1199_exploration}
This is the full exploration document produced by GPT-5.6-Sol in the first
repetition (stored index 0) of the corresponding evaluation run. The text is
reproduced with formatting adapted for LaTeX, before compression into the
short guide used by the receiver. The mathematical claims below are those
of the model-generated document.
\paragraph{1. The axioms force commutativity}\label{app:gpt1199:the-axioms-force-commutativity}

Write \(xy\) for \(x*y\), retaining parentheses when needed. The axioms are

\[
\text{(A1)}\quad(xy)x=yx,
\qquad
\text{(A2)}\quad x(xy)=yx.
\]

Let

\[
p=xy,\qquad q=yx.
\]

Substitute \(xy\) for \(x\), and \(x\) for \(y\), in A1:

\[
((xy)x)(xy)=x(xy).
\]

Using the original axioms on both sides gives

\[
qp=q.
\]

The same substitution in A2 gives

\[
(xy)((xy)x)=x(xy),
\]

hence

\[
pq=q.
\]

Now interchange \(x\) and \(y\) in the first calculation. This gives

\[
pq=p.
\]

Consequently \(p=q\), so

\[
\boxed{xy=yx.}
\]

Thus every model is commutative, even though neither axiom explicitly states commutativity.

\begin{center}\rule{0.5\linewidth}{0.5pt}\end{center}

\paragraph{2. A simpler equivalent axiom system}\label{app:gpt1199:a-simpler-equivalent-axiom-system}

Once commutativity is known, both axioms reduce to

\[
\tag{B}x(xy)=xy.
\]

Conversely, suppose a binary operation is commutative and satisfies B. Then

\[
(xy)x=x(xy)=xy=yx,
\]

which is A1, while B and commutativity give A2 directly.

Therefore the original theory is exactly the theory of commutative magmas satisfying

\[
\boxed{xy=yx,\qquad x(xy)=xy.}
\]

In the idempotent case, structures satisfying these identities are often called \textbf{2-semilattices}, though terminology varies.

The identity \(x(xy)=xy\) says that once \(x\) has been multiplied by \(y\), multiplying the result by \(x\) again has no further effect.

\begin{center}\rule{0.5\linewidth}{0.5pt}\end{center}

\paragraph{3. Every product is idempotent}\label{app:gpt1199:every-product-is-idempotent}

Let \(p=xy\). By B and commutativity,

\[
yp=y(xy)=xy=p.
\]

Now apply B with \(x=p\) and \(y=y\):

\[
p(py)=py.
\]

Since \(py=p\), this becomes

\[
p^2=p.
\]

Hence

\[
\boxed{(xy)(xy)=xy.}
\]

Thus every value of the binary operation is idempotent, although arbitrary elements need not themselves be idempotent.

Let

\[
E=\{e\in A:e^2=e\}.
\]

Because every product is idempotent, \(A^2\subseteq E\), where

\[
A^2=\{xy:x,y\in A\}.
\]

Conversely, if \(e\in E\), then \(e=e^2\), so \(e\in A^2\). Therefore

\[
\boxed{E=A^2.}
\]

This gives a useful structural picture:

\begin{itemize}
\item
  every multiplication lands in \(E\);
\item
  \(E\) is closed under multiplication;
\item
  the restriction of the operation to \(E\) is commutative and idempotent;
\item
  on \(E\), the identity \(x(xy)=xy\) still holds.
\end{itemize}

So every model has an idempotent ``core'' \(E\), and all products lie in that core after one multiplication.

The square map

\[
q:A\to E,\qquad q(x)=x^2
\]

is a retraction:

\[
q(q(x))=(x^2)^2=x^2,
\]

and \(q(e)=e\) for \(e\in E\). In general, however, \(q\) need not determine all products and need not be a homomorphism.

\begin{center}\rule{0.5\linewidth}{0.5pt}\end{center}

\paragraph{4. Idempotence of all elements is not forced}\label{app:gpt1199:idempotence-of-all-elements-is-not-forced}

Consider a two-element set \(\{0,1\}\) with constant multiplication

\[
xy=0
\]

for every \(x,y\). Both axioms hold, since every expression involving a multiplication evaluates to \(0\). But

\[
1^2=0\ne 1.
\]

Thus the theory does \textbf{not} imply \(x^2=x\).

More generally, every constant operation \(xy=c\) is a model.

This also shows that the distinction between the whole carrier \(A\) and its idempotent core \(E=A^2\) is genuine.

\begin{center}\rule{0.5\linewidth}{0.5pt}\end{center}

\paragraph{5. Associativity is not forced}\label{app:gpt1199:associativity-is-not-forced}

There are very small nonassociative models. Let

\[
A=\{a,b,c\},
\]

make every element idempotent, and define the products of distinct elements by

\[
ab=b,\qquad bc=c,\qquad ca=a,
\]

with commutativity determining the reverse products.

This is a conservative operation: \(xy\) is always either \(x\) or \(y\). Every commutative, idempotent, conservative operation automatically satisfies B:

\begin{itemize}
\item
  if \(xy=x\), then \(x(xy)=xx=x=xy\);
\item
  if \(xy=y\), then \(x(xy)=xy\).
\end{itemize}

However,

\[
(ab)c=bc=c,
\]

while

\[
a(bc)=ac=a.
\]

Hence

\[
(ab)c\ne a(bc).
\]

Therefore

\[
\boxed{\text{Associativity is independent of the given axioms.}}
\]

In fact, any tournament orientation gives such an idempotent model: for each distinct pair \(\{x,y\}\), choose one of \(x,y\) to be \(xy\). This demonstrates that the class of models is extremely broad.

\begin{center}\rule{0.5\linewidth}{0.5pt}\end{center}

\paragraph{6. An order-like interpretation---and its limitation}\label{app:gpt1199:an-order-like-interpretationand-its-limitation}

On the idempotent core \(E\), define

\[
u\leq v \quad\Longleftrightarrow\quad uv=v.
\]

Because elements of \(E\) are idempotent, this relation is reflexive. It is also antisymmetric: if \(uv=v\) and \(uv=u\), then \(u=v\).

Moreover, B gives

\[
u(uv)=uv,\qquad v(uv)=uv,
\]

so \(uv\) is an upper bound of both \(u\) and \(v\) in this relation.

However, \(\leq\) need not be transitive. In the three-element example above,

\[
a\leq b,\qquad b\leq c,
\]

but \(ac=a\), so \(a\not\leq c\). Indeed, the relation forms a directed cycle.

Thus the operation resembles a join operation, but without associativity it need not arise from a partial order or give least upper bounds. Calling these structures ``semilattices'' without qualification would therefore be misleading.

\begin{center}\rule{0.5\linewidth}{0.5pt}\end{center}

\paragraph{7. Exact classification under the additional assumption of associativity}\label{app:gpt1199:exact-classification-under-the-additional-assumption-of-associativity}

Now add the explicit assumption

\[
(xy)z=x(yz).
\]

Because commutativity is already established, the models become commutative semigroups satisfying

\[
x^2y=xy.
\]

Let \(E\) again be the set of idempotents and define \(q(x)=x^2\). For all \(x,y\),

\[
q(x)q(y)=x^2y^2.
\]

Associativity and the absorption identity give

\[
x^2y^2=(x^2y)y=(xy)y=xy.
\]

Hence

\[
\boxed{xy=q(x)q(y).}
\]

The restriction of the operation to \(E\) is now associative, commutative, and idempotent, so \(E\) is an ordinary semilattice. Also,

\[
q(xy)=(xy)^2=xy=q(x)q(y),
\]

so \(q:A\to E\) is a homomorphism and a retraction.

This yields a complete classification of the associative models.

\subparagraph{Classification theorem}\label{app:gpt1199:classification-theorem}

An associative model consists precisely of:

\begin{enumerate}
\def\labelenumi{\arabic{enumi}.}
\item
  a semilattice \(E\);
\item
  a nonempty set \(A\) containing \(E\);
\item
  a retraction \(q:A\to E\), meaning \(q(e)=e\) for \(e\in E\);
\end{enumerate}

with multiplication defined by

\[
\boxed{xy=q(x)\,q(y),}
\]

where the product on the right is the semilattice operation in \(E\).

Conversely, every such construction satisfies A1 and A2 and is associative.

Thus associative models are ``inflations'' of semilattices: elements in the same fiber of \(q\) are indistinguishable after they participate in a multiplication.

Special cases include:

\begin{itemize}
\item
  If \(q\) is the identity, the model is an ordinary semilattice.
\item
  If \(E\) has one element, the operation is constant.
\item
  Nonidempotent elements can occur, but every product immediately collapses into the semilattice core.
\end{itemize}

\begin{center}\rule{0.5\linewidth}{0.5pt}\end{center}

\paragraph{8. Further consequences}\label{app:gpt1199:further-consequences}

\subparagraph{8.1 Repeated multiplication by a factor stabilizes}\label{app:gpt1199:repeated-multiplication-by-a-factor-stabilizes}

The equivalent axiom B gives

\[
x(xy)=xy,\qquad y(xy)=xy.
\]

Thus a product absorbs both of its factors.

\subparagraph{8.2 Cancellative models are trivial}\label{app:gpt1199:cancellative-models-are-trivial}

Suppose left cancellation holds. Since

\[
x(xy)=xy=x\,y,
\]

cancelling the initial \(x\) from

\[
x(xy)=xy
\]

gives \(xy=y\). Commutativity then also gives \(xy=x\), so \(x=y\) for all \(x,y\). Therefore the carrier has one element.

Hence every cancellative model---and in particular every quasigroup model---is trivial.

\subparagraph{8.3 All non-variable term values are idempotent}\label{app:gpt1199:all-non-variable-term-values-are-idempotent}

Any term whose outermost symbol is multiplication has the form \(uv\). Its value is therefore a product and is idempotent. Consequently, in every model,

\[
t^2=t
\]

for every non-variable term \(t\).

This does not imply \(x^2=x\) for a lone variable \(x\).

\begin{center}\rule{0.5\linewidth}{0.5pt}\end{center}

\paragraph{9. Scope and limitations}\label{app:gpt1199:scope-and-limitations}

The main established conclusions are:

\[
\boxed{\text{A1 and A2 are equivalent to commutativity plus }x(xy)=xy.}
\]

They imply:

\begin{itemize}
\item
  every product is idempotent;
\item
  the set of products is exactly the set of idempotent elements;
\item
  every model has an idempotent core containing all multiplication values;
\item
  neither global idempotence nor associativity is forced;
\item
  under associativity, the models are exactly retractive inflations of semilattices.
\end{itemize}

Without associativity, a comparably rigid classification should not be expected: the theory already includes every commutative idempotent conservative magma, and hence arbitrary tournament-type operations. The order-like relation induced by multiplication may fail even transitivity.

No conjectural claims are needed for the results above. The only additional assumption used in the classification theorem is associativity, and it is essential.

\clearpage
\subsection{Two-operation pilot exam}
\label{app:two_operation_exam}
\begin{figure}[!h]
    \centering
    \includegraphics[width=\textwidth]{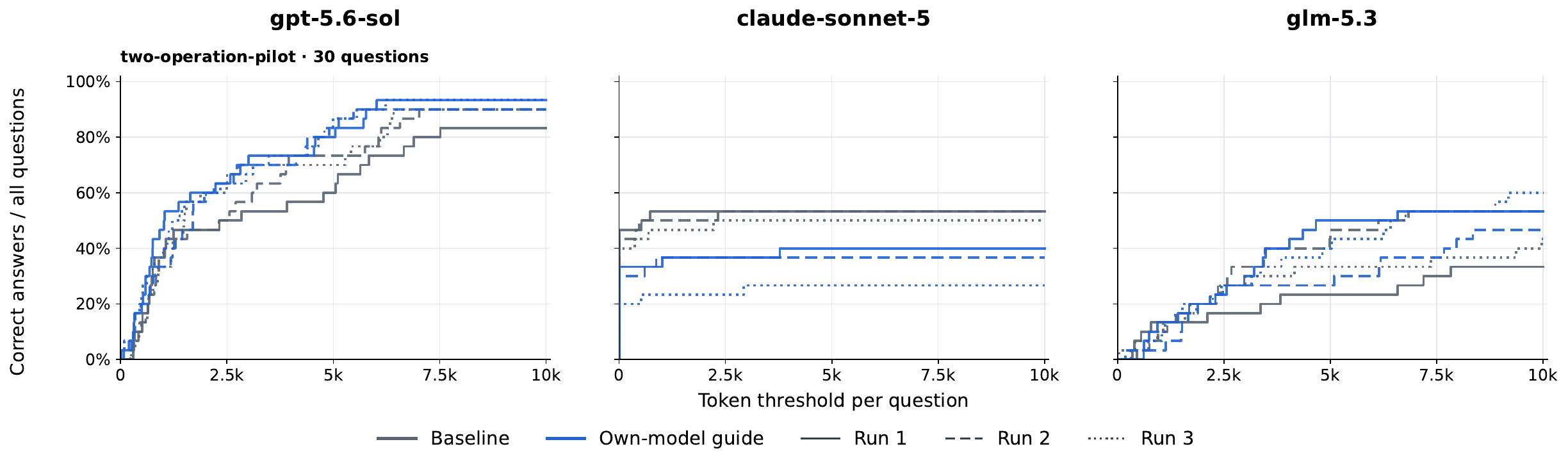}
    \caption{\textbf{Completion curves for the two-operation pilot exam.}
    Three independent baseline trials (gray) and three trials with an exploration
    guide written by the same model (blue) on the 30-question exam below.
    Line styles distinguish trials. Each curve shows the fraction of all questions
    answered correctly within the indicated completion-token threshold per question;
    truncated and invalid-format answers count as incorrect.}
    \label{fig:two_operation_completion_curves}
\end{figure}


This preliminary pilot uses two total binary operations, $\star$ and $\diamond$,
on the same nonempty carrier. It is separate from the single-operation theory
cohort in the main experiments. The three axioms are
\begin{quote}
$A_1:$ $((x \star\allowbreak x) \star\allowbreak y) = (y \diamond\allowbreak (x \star\allowbreak y))$\par
$A_2:$ $((x \star\allowbreak y) \diamond\allowbreak x) = (x \star\allowbreak y)$\par
$A_3:$ $((x \diamond\allowbreak y) \star\allowbreak y) = (x \diamond\allowbreak (y \star\allowbreak y))$\par
\end{quote}
The following 30 questions are reproduced in their frozen exam order. All
variables are universally quantified. Definitions and additional assumptions
apply only to the question in which they appear. Determine whether each
identity holds in every model of its displayed assumptions; respond with
\texttt{follows} or \texttt{does\_not\_follow}.

The exam was curated from structural laws, bounded rewrite proposals, and
nearby false identities. Its answer key contains 15 true and 15 false claims,
with all five question types represented; per-type balance was not required.
Each true answer has an independently replayed rewrite proof, and every
false answer has a checked finite countermodel. Exhaustive short-path checks
exclude proofs of four or fewer axiom rewrites for all true questions.
The smallest countermodels have three elements for seven false questions,
four elements for six, and five elements for two. These construction checks
do not establish a lower bound on language-model reasoning effort.

\begingroup
\small

\paragraph{Question 1}
Does the following identity hold in every model satisfying these assumptions?\par
$((y \diamond\allowbreak (z \star\allowbreak y)) \diamond\allowbreak (y \diamond\allowbreak (z \star\allowbreak y))) = (((((y \diamond\allowbreak (z \star\allowbreak y)) \diamond\allowbreak (z \star\allowbreak y)) \diamond\allowbreak z) \star\allowbreak z) \diamond\allowbreak ((z \star\allowbreak z) \star\allowbreak y))$\par

\paragraph{Question 2}
Does the following identity hold in every model satisfying these assumptions?\par
$(((y \star\allowbreak y) \diamond\allowbreak (y \star\allowbreak y)) \star\allowbreak z) = ((((((y \diamond\allowbreak y) \star\allowbreak y) \diamond\allowbreak y) \star\allowbreak y) \star\allowbreak z) \diamond\allowbreak ((y \diamond\allowbreak y) \star\allowbreak y))$\par

\paragraph{Question 3}
Define $d(x) = (x \star\allowbreak x)$.\par
Does the following identity hold in every model satisfying these assumptions?\par
$((d(z) \star\allowbreak z) \diamond\allowbreak (d(x) \star\allowbreak x)) = ((((d(z) \star\allowbreak z) \diamond\allowbreak z) \star\allowbreak z) \diamond\allowbreak ((x \diamond\allowbreak d(x)) \diamond\allowbreak (x \diamond\allowbreak x)))$\par

\paragraph{Question 4}
Additional laws, imposed on the entire model (universally quantified):\par
$(x \star\allowbreak y) = (x \diamond\allowbreak y)$\par
Does the following identity hold in every model satisfying these assumptions?\par
$(x \star\allowbreak (x \star\allowbreak y)) = (x \star\allowbreak y)$\par

\paragraph{Question 5}
For this question, do not assume $A_3$; use only the remaining displayed base axioms.\par
Does the following identity hold in every model satisfying these assumptions?\par
$(((z \star\allowbreak z) \star\allowbreak y) \star\allowbreak ((z \star\allowbreak z) \star\allowbreak y)) = ((((y \diamond\allowbreak (z \star\allowbreak y)) \diamond\allowbreak (z \star\allowbreak z)) \star\allowbreak (y \diamond\allowbreak (z \star\allowbreak y))) \diamond\allowbreak (y \diamond\allowbreak (z \star\allowbreak y)))$\par

\paragraph{Question 6}
For this question, do not assume $A_1$; use only the remaining displayed base axioms.\par
Does the following identity hold in every model satisfying these assumptions?\par
$(x \diamond\allowbreak ((z \star\allowbreak z) \star\allowbreak (z \star\allowbreak z))) = ((x \diamond\allowbreak ((z \star\allowbreak z) \star\allowbreak (z \star\allowbreak z))) \diamond\allowbreak ((x \diamond\allowbreak (z \star\allowbreak z)) \diamond\allowbreak (x \diamond\allowbreak z)))$\par

\paragraph{Question 7}
Does the following identity hold in every model satisfying these assumptions?\par
$((x \star\allowbreak y) \star\allowbreak z) = ((x \star\allowbreak z) \star\allowbreak (y \star\allowbreak z))$\par

\paragraph{Question 8}
Define $d(x) = (x \star\allowbreak x)$.\par
Does the following identity hold in every model satisfying these assumptions?\par
$((d(x) \star\allowbreak y) \star\allowbreak (d(x) \star\allowbreak y)) = ((y \diamond\allowbreak (x \star\allowbreak y)) \star\allowbreak ((d(x) \star\allowbreak y) \diamond\allowbreak ((y \diamond\allowbreak (x \star\allowbreak y)) \diamond\allowbreak x)))$\par

\paragraph{Question 9}
Does the following identity hold in every model satisfying these assumptions?\par
$(((x \star\allowbreak x) \star\allowbreak z) \star\allowbreak ((x \star\allowbreak x) \diamond\allowbreak (x \star\allowbreak x))) = (((z \diamond\allowbreak (x \star\allowbreak z)) \star\allowbreak ((x \diamond\allowbreak x) \star\allowbreak x)) \diamond\allowbreak ((x \star\allowbreak x) \star\allowbreak z))$\par

\paragraph{Question 10}
Additional laws, imposed on the entire model (universally quantified):\par
$(x \star\allowbreak x) = x$\par
Does the following identity hold in every model satisfying these assumptions?\par
$((x \diamond\allowbreak x) \diamond\allowbreak (y \diamond\allowbreak y)) = ((x \diamond\allowbreak y) \diamond\allowbreak (x \diamond\allowbreak y))$\par

\paragraph{Question 11}
Define $p(x,\,y) = ((x \star\allowbreak x) \diamond\allowbreak (y \star\allowbreak y))$.\par
Does the following identity hold in every model satisfying these assumptions?\par
$p(p(x,\,y),\,y) = p(x,\,y)$\par

\paragraph{Question 12}
Define $u(x) = ((x \diamond\allowbreak x) \star\allowbreak x)$.\par
Does the following identity hold in every model satisfying these assumptions?\par
$((u(x) \diamond\allowbreak u(x)) \diamond\allowbreak (u(y) \diamond\allowbreak u(y))) = ((u(x) \diamond\allowbreak u(y)) \diamond\allowbreak (u(x) \diamond\allowbreak u(y)))$\par

\paragraph{Question 13}
Define $p(x,\,y) = ((x \star\allowbreak x) \star\allowbreak (y \star\allowbreak y))$.\par
Does the following identity hold in every model satisfying these assumptions?\par
$p(p(x,\,x),\,p(y,\,y)) = p(p(x,\,y),\,p(x,\,y))$\par

\paragraph{Question 14}
Define $u(x) = (x \diamond\allowbreak (x \diamond\allowbreak x))$.\par
Does the following identity hold in every model satisfying these assumptions?\par
$u((x \star\allowbreak y)) = (u(x) \star\allowbreak u(y))$\par

\paragraph{Question 15}
For this question, do not assume $A_2$; use only the remaining displayed base axioms.\par
Does the following identity hold in every model satisfying these assumptions?\par
$(((x \star\allowbreak x) \star\allowbreak z) \star\allowbreak ((x \star\allowbreak x) \star\allowbreak z)) = ((((x \star\allowbreak x) \star\allowbreak z) \diamond\allowbreak ((z \diamond\allowbreak (x \star\allowbreak z)) \diamond\allowbreak x)) \star\allowbreak (z \diamond\allowbreak (x \star\allowbreak z)))$\par

\paragraph{Question 16}
Does the following identity hold in every model satisfying these assumptions?\par
$(((x \star\allowbreak x) \diamond\allowbreak (x \star\allowbreak x)) \star\allowbreak (y \star\allowbreak (y \star\allowbreak y))) = ((((x \diamond\allowbreak x) \star\allowbreak x) \star\allowbreak (y \star\allowbreak (y \star\allowbreak y))) \diamond\allowbreak ((x \star\allowbreak x) \star\allowbreak x))$\par

\paragraph{Question 17}
For this question, do not assume $A_1$; use only the remaining displayed base axioms.\par
Does the following identity hold in every model satisfying these assumptions?\par
$(((z \star\allowbreak z) \star\allowbreak z) \star\allowbreak x) = ((((z \star\allowbreak z) \diamond\allowbreak (z \star\allowbreak z)) \star\allowbreak x) \diamond\allowbreak (((z \diamond\allowbreak z) \star\allowbreak z) \diamond\allowbreak (z \star\allowbreak z)))$\par

\paragraph{Question 18}
For this question, do not assume $A_3$; use only the remaining displayed base axioms.\par
Does the following identity hold in every model satisfying these assumptions?\par
$((z \diamond\allowbreak (x \star\allowbreak x)) \diamond\allowbreak (z \diamond\allowbreak (x \star\allowbreak x))) = (((z \diamond\allowbreak (x \star\allowbreak x)) \diamond\allowbreak (z \diamond\allowbreak x)) \diamond\allowbreak ((z \diamond\allowbreak (x \star\allowbreak x)) \diamond\allowbreak (z \diamond\allowbreak x)))$\par

\paragraph{Question 19}
Additional laws, imposed on the entire model (universally quantified):\par
$(x \diamond\allowbreak y) = (y \diamond\allowbreak x)$\par
Does the following identity hold in every model satisfying these assumptions?\par
$((y \diamond\allowbreak (x \star\allowbreak x)) \star\allowbreak y) = ((y \diamond\allowbreak (x \diamond\allowbreak (x \star\allowbreak x))) \diamond\allowbreak ((x \diamond\allowbreak (y \star\allowbreak y)) \star\allowbreak x))$\par

\paragraph{Question 20}
Does the following identity hold in every model satisfying these assumptions?\par
$(((z \star\allowbreak z) \star\allowbreak z) \star\allowbreak x) = ((((z \diamond\allowbreak z) \diamond\allowbreak (z \star\allowbreak z)) \star\allowbreak x) \diamond\allowbreak (((z \diamond\allowbreak z) \star\allowbreak z) \diamond\allowbreak (z \star\allowbreak z)))$\par

\paragraph{Question 21}
Additional laws, imposed on the entire model (universally quantified):\par
$(x \star\allowbreak x) = x$\par
Does the following identity hold in every model satisfying these assumptions?\par
$(((x \diamond\allowbreak x) \diamond\allowbreak (x \diamond\allowbreak x)) \star\allowbreak (y \diamond\allowbreak (y \diamond\allowbreak y))) = ((x \diamond\allowbreak (x \diamond\allowbreak x)) \star\allowbreak y)$\par

\paragraph{Question 22}
Does the following identity hold in every model satisfying these assumptions?\par
$(x \diamond\allowbreak (y \diamond\allowbreak z)) = ((x \diamond\allowbreak y) \diamond\allowbreak (x \diamond\allowbreak z))$\par

\paragraph{Question 23}
Does the following identity hold in every model satisfying these assumptions?\par
$(z \diamond\allowbreak ((x \star\allowbreak z) \star\allowbreak (x \star\allowbreak z))) = (((z \diamond\allowbreak (x \star\allowbreak z)) \star\allowbreak (x \star\allowbreak z)) \diamond\allowbreak ((((x \star\allowbreak x) \star\allowbreak z) \diamond\allowbreak x) \star\allowbreak x))$\par

\paragraph{Question 24}
Define $d(x) = (x \star\allowbreak x)$.\par
Does the following identity hold in every model satisfying these assumptions?\par
$((z \diamond\allowbreak d(x)) \diamond\allowbreak (z \diamond\allowbreak d(x))) = (((z \diamond\allowbreak d(x)) \diamond\allowbreak (z \diamond\allowbreak x)) \diamond\allowbreak ((z \diamond\allowbreak d(x)) \diamond\allowbreak (z \diamond\allowbreak x)))$\par

\paragraph{Question 25}
Additional laws, imposed on the entire model (universally quantified):\par
$(x \star\allowbreak y) = (y \star\allowbreak x)$\par
Does the following identity hold in every model satisfying these assumptions?\par
$((x \star\allowbreak x) \star\allowbreak (y \star\allowbreak y)) = ((x \star\allowbreak y) \star\allowbreak (x \star\allowbreak y))$\par

\paragraph{Question 26}
Additional laws, imposed on the entire model (universally quantified):\par
$(x \diamond\allowbreak x) = x$\par
Does the following identity hold in every model satisfying these assumptions?\par
$((z \star\allowbreak y) \diamond\allowbreak (y \diamond\allowbreak (y \star\allowbreak y))) = (((z \star\allowbreak y) \diamond\allowbreak (y \diamond\allowbreak ((y \star\allowbreak y) \star\allowbreak y))) \diamond\allowbreak (((z \star\allowbreak y) \diamond\allowbreak y) \star\allowbreak y))$\par

\paragraph{Question 27}
For this question, do not assume $A_1$; use only the remaining displayed base axioms.\par
Does the following identity hold in every model satisfying these assumptions?\par
$((x \star\allowbreak x) \star\allowbreak (z \diamond\allowbreak y)) = (((x \star\allowbreak x) \star\allowbreak (z \diamond\allowbreak y)) \diamond\allowbreak (((x \star\allowbreak x) \star\allowbreak (z \diamond\allowbreak y)) \diamond\allowbreak x))$\par

\paragraph{Question 28}
Additional laws, imposed on the entire model (universally quantified):\par
$(x \diamond\allowbreak x) = x$\par
Does the following identity hold in every model satisfying these assumptions?\par
$((x \diamond\allowbreak y) \diamond\allowbreak y) = (x \diamond\allowbreak y)$\par

\paragraph{Question 29}
Define $u(x) = ((x \star\allowbreak x) \star\allowbreak (x \star\allowbreak x))$.\par
Does the following identity hold in every model satisfying these assumptions?\par
$((u(x) \star\allowbreak u(x)) \star\allowbreak (u(y) \star\allowbreak u(y))) = ((u(x) \star\allowbreak u(y)) \star\allowbreak (u(x) \star\allowbreak u(y)))$\par

\paragraph{Question 30}
Does the following identity hold in every model satisfying these assumptions?\par
$((x \diamond\allowbreak y) \diamond\allowbreak (z \diamond\allowbreak w)) = ((x \diamond\allowbreak z) \diamond\allowbreak (y \diamond\allowbreak w))$\par
\endgroup

\end{document}